\documentclass[11pt]{fairmeta}
\usepackage{style}

\newcommand{\method}{ReClassic}

\hypersetup{pdftitle={The Return of Classical Operators: Medical Image Segmentation in the LLM Era}}

\title{The Return of Classical Operators:\\ Medical Image Segmentation in the LLM Era}

\author[1]{Qing Xu}
\author[1,*]{Zhen Chen}

\affiliation[1]{Department of Data Science and Artificial Intelligence, The Hong Kong Polytechnic University, Hong Kong SAR}
\contribution[*]{Corresponding author}

\abstract{Deep neural networks have dominated medical image segmentation for a decade, yet their segmentation knowledge is implicit in millions of parameters, making each decision difficult to trace and correct. Classical operators express this knowledge explicitly as formulas, but were set aside because every formula had to be designed by hand. We argue that they were constrained not only by their expressiveness, but also by slow human exploration, a bottleneck that large language models (LLMs) can now ease. To this end, we propose \method{}, an LLM-guided segmentation framework that discovers algorithms from classical operators. Our contributions are threefold. \textbf{(1) Segmentation as Algorithm Search}: We formulate segmentation as algorithm search, where each algorithm extracts evidence, forms regions, and adjusts boundaries with classical operators. \textbf{(2) LLM-Guided Refinement}: We design an iterative process that locates which of these three stages fails, and guides the LLM to revise its operators and formulas, while the coefficients are fitted by numerical optimization. \textbf{(3) Complexity-Regularized Selection}: We introduce an objective that balances accuracy against algorithm complexity, measured by the magnitude of its coefficients, and suppresses the formula terms whose accuracy gain cannot outweigh the complexity they add. At inference, the resulting algorithms require neither neural networks nor LLM calls. Remarkably, \method{} matches or exceeds seven deep networks in Dice on ultrasound, microscopy, and laparoscopic images, while running at 15 to 32 ms per image on a single CPU thread. With one to five annotated images, it surpasses all seven networks on every dataset, and achieves the highest average Dice among all methods. These results suggest that, in the LLM era, classical operators can return as an accurate, transparent, and lightweight solution for medical image segmentation.
}

\date{December, 2026}
\correspondence{\email{z.chen@polyu.edu.hk}}

\begin{document}
\thispagestyle{firstheader}
\maketitle

\section{Introduction}
\label{sec:intro}

\begin{figure}[t]
  \centering
  \includegraphics[width=\linewidth]{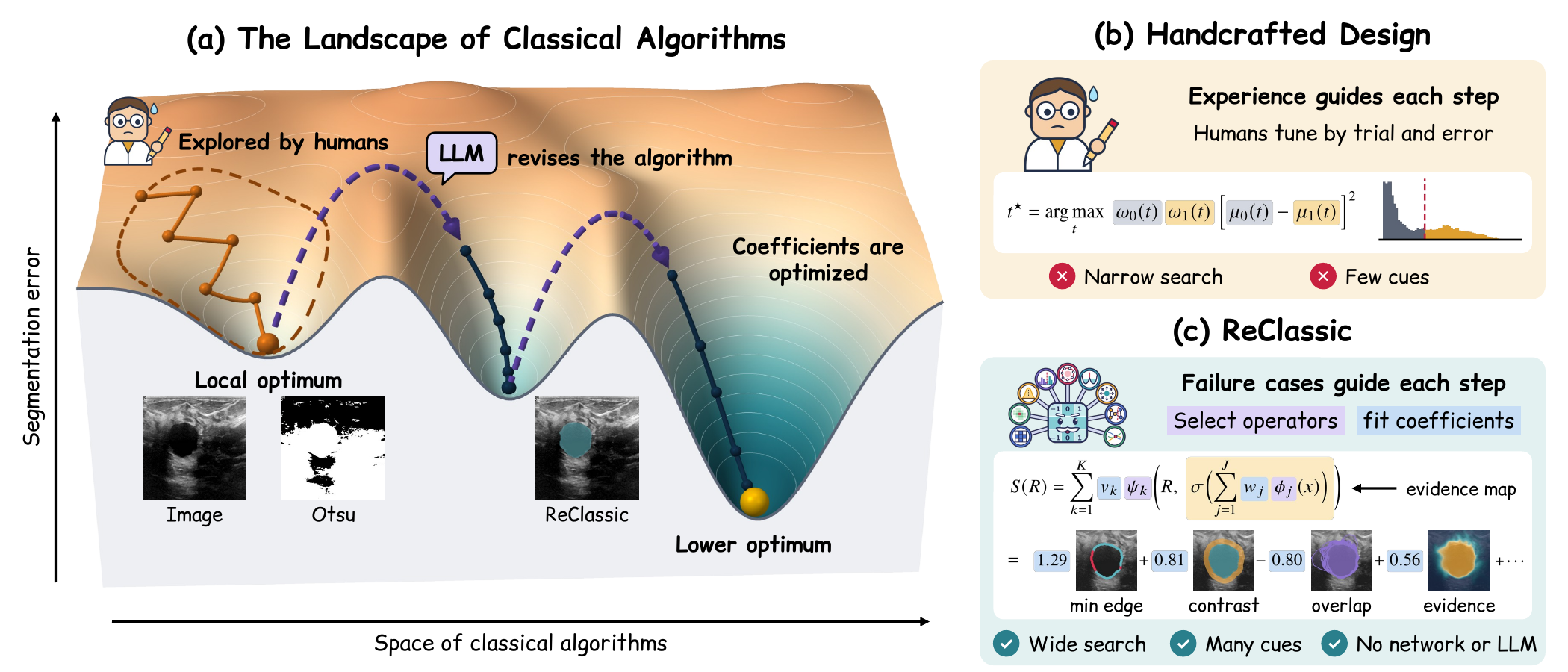}
  \caption{\textbf{Motivation of \method{}.} (a) A schematic error landscape over classical algorithms, where the surface is drawn for illustration. In the past, human experts explored a small region and stopped at a local optimum. Now, the LLM revises the algorithm to cross the barriers between structures, while numerical optimization fits the coefficients within each structure. The Otsu \citep{otsu1979threshold} mask and the result of \method{} are real outputs on the same image. (b) Handcrafted design relies on human experience, with Otsu thresholding as an example, where gray and yellow denote the two classes separated by a single threshold on the histogram. (c) Guided by failure cases, \method{} selects suitable operators (purple) and fits their coefficients (blue), and requires neither networks nor LLMs at inference. The score $S(R)$ of a region $R$ combines region features $\psi_k$ from the image and the evidence map, where the evidence map combines the features $\phi_j$ of each pixel $x$. The second row shows the formula on BUSI with real feature maps, where the minimum edge is the lower quartile of the gradient along the region boundary, and the other terms are omitted.}
  \label{fig:overview}
\end{figure}

Medical image segmentation is fundamental to computer-assisted diagnosis and intervention, and has attracted significant research attention~\citep{ronneberger2015u,isensee2021nnu}. For example, accurate delineation of surgical instruments supports visual guidance in minimally invasive surgery~\citep{garcia2021image}. Similarly, segmenting lesions in breast ultrasound assists tumor assessment~\citep{al2020dataset}, while segmenting nuclei in microscopy underpins quantitative cell analysis~\citep{caicedo2019nucleus}. In these scenarios, an algorithm should not only be accurate, but also be open to inspection by clinicians and deployable on ordinary hardware. These demands motivate the exploration of segmentation algorithms that are accurate, transparent, and lightweight.

The classical segmentation methods were built from explicit operators, such as thresholding~\citep{otsu1979threshold}, edge detection~\citep{canny1986computational}, watershed~\citep{vincent1991watersheds}, and active contours~\citep{kass1988snakes,chan2001active}. Each step of these methods can be read, tested, and modified, and most of them run on a CPU. However, their performance depends on how operators are composed and how parameters are set, which experts determined through manual trial and error. More seriously, a composition tuned for one modality rarely transfers to another, since contrast, texture, and artifacts differ substantially. Consequently, humans examined only a small fraction of the possible algorithms and often stopped at local optima, as illustrated in Fig.~\ref{fig:overview}(a) and (b), leaving the full potential of classical operators largely underexplored.

The advent of deep learning shifted the focus from designing operators to learning features. U-Net~\citep{ronneberger2015u} and its successors~\citep{isensee2021nnu,chen2024transunet} learn hierarchical representations from annotated images, and foundation models~\citep{kirillov2023segment,ma2024segment} extend this capability to promptable segmentation across modalities. Despite this advancement, the essential limitation of these networks is that segmentation knowledge is implicit in millions of weights, where a decision is difficult to trace or correct~\citep{rudin2019stop}. Moreover, learning these weights typically requires dense annotations~\citep{tajbakhsh2020embracing} and GPU training. In contrast, classical operators express this knowledge explicitly, but lack an efficient way to compose them. Recently, automated algorithm design has provided an opportunity to revisit classical operators. Kartezio~\citep{cortacero2023evolutionary} evolved explainable pipelines through genetic programming, yet its mutations are random and restricted to a fixed function library. Furthermore, large language models (LLMs) have advanced program search by proposing candidates as code and selecting them through execution~\citep{romera2024mathematical,novikov2025alphaevolve}. In medical imaging, coding agents built segmentation programs from labeled data~\citep{cao2026medical}, and a frozen multimodal model wrote classical code for each brain MRI scan~\citep{xu2026solving}. However, the former treated classical methods as one of several settings without optimizing their complexity, while the latter relies on the LLM for every case. As a result, it remains unclear how far classical operators can go when they are explored systematically. These observations raise a central question: \textit{\textbf{Can classical operators return if machines, rather than humans, explore them?}}

To answer this question, we propose \method{}, an LLM-guided segmentation framework that discovers algorithms from classical operators. Our core insight is that these operators were constrained not only by their expressiveness, but also by how slowly humans could explore their compositions. Since the structure of an algorithm is discrete, no gradient is available to move from one structure to another. As shown in Fig.~\ref{fig:overview}(a) and (c), \method{} fills this gap with an LLM, which reads the failure cases and edits the algorithm, in a role analogous to that of the gradient in SGD. Specifically, we formulate segmentation as algorithm search over classical operators, where each algorithm extracts evidence, forms regions, and adjusts boundaries in three explicit stages. To explore these algorithms, we design the LLM-Guided Refinement (LGR) that locates which of these stages fails in each round, and guides the LLM to revise its operators and formulas, while the coefficients are fitted by numerical optimization. Since each revision, termed an edit, is written as open-ended code, LGR can introduce new algorithm structures rather than only recombine predefined functions. We further introduce the Complexity-Regularized Selection (CRS) that measures algorithm complexity by the magnitude of its coefficients, and suppresses the formula terms whose accuracy gain cannot outweigh the complexity they add. The final algorithm is then fixed, requiring neither neural networks nor LLM calls at inference. We evaluate \method{} on surgical, microscopy, and ultrasound images against deep networks, few-shot methods, and genetic programming, where it matches or exceeds seven deep networks in Dice on all three datasets. Remarkably, it requires only 15 to 32 ms per image on a single CPU thread, which is 13.6 to 22.7 times faster than the most accurate network on each dataset. With only one to five annotated images, \method{} surpasses all seven networks on every dataset, and leads the second-best method by 5.21\% to 5.63\% in average Dice, revealing the untapped potential of classical operators.

The contributions of this work are summarized as follows:
\begin{itemize}
  \item We propose \method{}, an LLM-guided segmentation framework that formulates this task as algorithm search over classical operators, discovering accurate algorithms that run without neural networks or LLM calls at inference.
  \item We design the LLM-Guided Refinement (LGR) that locates the failing stage of an algorithm among evidence, region, and adjustment, and guides the LLM to revise its operators and formulas, while the coefficients are fitted by numerical optimization.
  \item We introduce the Complexity-Regularized Selection (CRS) that suppresses the formula terms whose accuracy gain cannot outweigh the complexity they add, balancing the accuracy and the complexity of an algorithm by a single hyperparameter.
  \item We evaluate \method{} on three surgical, microscopy, and ultrasound datasets with full and few-shot annotations, and analyze the adopted operators and formula lengths.
\end{itemize}

\section{Related Work}
\label{sec:related}

\subsection{Medical Image Segmentation}
Medical image segmentation delineates anatomical structures, lesions, and instruments, providing quantitative evidence for diagnosis and intervention. Before the advent of deep learning, it was formulated as the explicit design of operators and energy functions~\citep{pham2000current}. At the pixel level, thresholding~\citep{otsu1979threshold} separated regions by intensity, while edge detection~\citep{canny1986computational} located boundaries through gradients. At the region level, watershed~\citep{vincent1991watersheds} partitioned images into catchment basins. Furthermore, active contours~\citep{kass1988snakes,chan2001active} evolved curves by minimizing energies that combined image evidence with contour smoothness. These methods made every decision explicit, which allowed an error to be traced to a specific step. However, each operator captures only a limited cue, and a practical algorithm requires composing several operators with carefully chosen parameters. Consequently, classical segmentation demands extensive exploration of operator compositions, which was done manually.

Deep learning replaced this manual process with end-to-end feature learning. U-Net~\citep{ronneberger2015u} introduced an encoder-decoder architecture with skip connections, and nnU-Net~\citep{isensee2021nnu} automatically configured preprocessing, architecture, and training for each dataset. TransUNet~\citep{chen2024transunet} further incorporated transformers to capture long-range dependencies. More recently, foundation models such as SAM~\citep{kirillov2023segment} and MedSAM~\citep{ma2024segment} enabled promptable segmentation across diverse targets and modalities. To reduce manual prompting, MedSAM-Agent~\citep{liu2026medsam} trained a multimodal LLM to operate interactive segmentation tools through multi-turn refinement. Despite these advances, existing methods predominantly store segmentation knowledge in network weights, limiting the inspection and correction of individual decisions. In contrast, our \method{} expresses this knowledge as an algorithm composed of classical operators, where each step can be inspected, tested, and modified.

\subsection{Automated Algorithm Discovery}
Automated algorithm discovery searches for algorithms rather than network weights, and thus offers a natural way to explore operator compositions. In image processing, this problem has long been studied through genetic programming, which encodes candidate programs as graphs of image functions and improves them by mutation and selection. Harding \emph{et al.}~\citeyearpar{harding2012cartesian} combined Cartesian genetic programming with domain-specific image processing functions. Building on this paradigm, Kartezio~\citep{cortacero2023evolutionary} evolved explainable pipelines for biomedical images from a library of 42 functions, approaching deep learning methods in cell segmentation with far fewer training images. While these methods produced transparent programs, their mutations are random, and the function library, preprocessing, and endpoint are specified in advance. Moreover, program size was not part of the fitness function in Kartezio. In this context, semantic guidance and explicit control of complexity emerge as key requirements for discovering interpretable algorithms.

LLMs provide such semantic guidance by writing and revising programs directly. FunSearch~\citep{romera2024mathematical} paired an LLM with an automated evaluator to discover mathematical constructions, and AlphaEvolve~\citep{novikov2025alphaevolve} extended this evolution to larger codebases. EoH~\citep{liu2024evolution} evolved natural-language ideas together with code, ReEvo~\citep{ye2024reevo} introduced reflective feedback, and LLM-SR~\citep{shojaee2025llm} discovered scientific equations as programs. In medicine, recent studies evolved decision programs for triage and consultation~\citep{sviridov2026llm}, synthesized decision rules for tabular clinical data~\citep{xu2026medical}, and generated feature extraction code for scar classification~\citep{wang2026llms}. For segmentation, Cao \emph{et al.}~\citeyearpar{cao2026medical} evaluated coding agents that built segmentation programs with and without neural networks, while Xu \emph{et al.}~\citeyearpar{xu2026solving} generated classical image processing code for each brain MRI scan. Despite the progress, existing methods either addressed tasks without dense prediction, treated classical operators as one of several settings, or relied on the LLM for every case, limiting the understanding of what these operators can achieve alone. Different from these approaches, our \method{} takes classical operators as the object of discovery. It locates the failing stage of an algorithm before each revision, controls algorithm complexity by an explicit regularization, and returns a fixed algorithm free of LLM calls.

\section{Method}
\label{sec:method}

\begin{figure}[t]
  \centering
  \includegraphics[width=\linewidth]{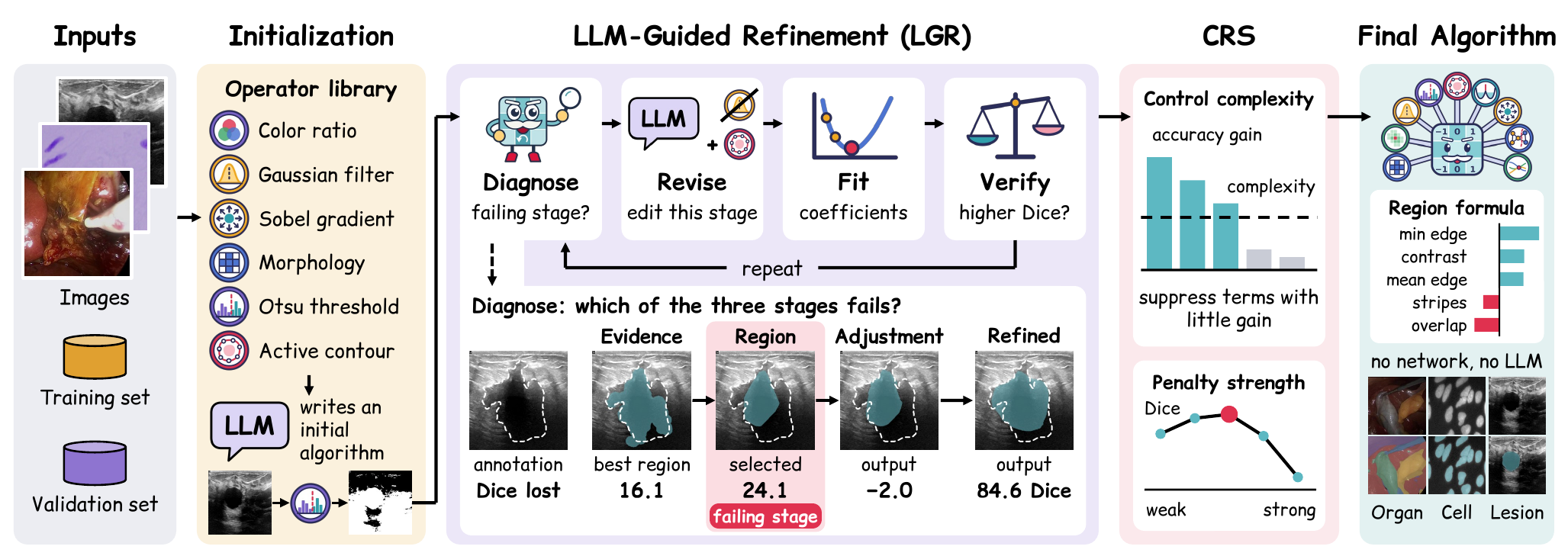}
  \caption{\textbf{The framework of \method{}.} An LLM writes an initial algorithm from an operator library, and the LLM-Guided Refinement (LGR) improves it over multiple rounds. Each algorithm consists of three stages, \textit{i.e.}, evidence, region, and adjustment, and each round locates the failing stage, revises its operators, fits the coefficients, and verifies the gain. The Complexity-Regularized Selection (CRS) then controls algorithm complexity as a regularization, where the terms with little accuracy gain are suppressed. The panel below details the diagnose step by a real case from breast ultrasound, where white dashed lines denote the annotation, and the numbers denote the Dice (\%) lost at each stage, with a negative value indicating an improvement. The region stage loses the most Dice and is thus the failing stage. The curve of penalty strength is the cross-validated Dice on BUSI, the region formula is from the BUSI algorithm, and the term bars are illustrative.}
  \label{fig:framework}
\end{figure}

We present the \method{} framework in Fig.~\ref{fig:framework}, which discovers segmentation algorithms from classical operators. We first formulate segmentation as algorithm search, which defines the structure of an algorithm and the objective of the search. To solve this problem, we design the LLM-Guided Refinement (LGR) to locate the failing stage of an algorithm and revise its operators and formulas, and the Complexity-Regularized Selection (CRS) to control its complexity. The final algorithm is fixed after the search, and thus requires neither neural networks nor LLM calls at inference, while each stage can be inspected, tested, and edited.

\subsection{Segmentation as Algorithm Search}
\label{sec:search}
Deep networks formulate segmentation as learning a mapping with a large number of continuous parameters, where the knowledge of a task is stored in weights that cannot be directly interpreted or edited. In contrast, classical algorithms express this knowledge as explicit steps, but each step is designed manually for a specific target. To combine automatic optimization with explicit steps, we formulate segmentation as algorithm search, where the object to be optimized is the algorithm itself rather than network weights.

Specifically, given a training set $\mathcal{D}_{\rm tr}=\{(x_n,y_n)\}_{n=1}^{N}$ with image $x_n$ and annotation $y_n$, an algorithm $a$ predicts the mask $\hat{y}_n=a(x_n)$ by composing operators from a library $\mathcal{O}$, which covers color, filtering, gradient, morphology, threshold, and energy operators. As shown in Fig.~\ref{fig:framework}, we organize each algorithm into three stages that are executed in order, namely evidence, region, and adjustment. The \textit{evidence} stage applies these operators to compute the features of each pixel, such as smoothed intensity, local contrast, and edge strength, and combines them by explicit formulas into an evidence map, which indicates how likely each pixel belongs to the target. The \textit{region} stage converts this map into regions according to the task. For nuclei, a single threshold is sufficient. For surgical scenes, each pixel is assigned to the class with the highest evidence. For breast ultrasound, where shadows resemble lesions, multiple thresholds produce several regions, and another formula ranks them by region features, such as boundary gradient and contrast. The \textit{adjustment} stage aligns the boundaries of these regions with the image by classical operators, such as contour search, local Otsu thresholding, and guided filtering, and outputs the final mask. In this way, each stage only handles one subproblem, and thus its intermediate result can be displayed and checked independently of the others.

This structure is shared by all algorithms, while the operators and formulas in each stage are discovered for each task, allowing every decision to be traced to a specific stage. Let $\mathcal{A}$ denote the set of such algorithms. To obtain an algorithm that is both accurate and concise, the search objective is formulated as:
\begin{equation}
  \max_{a\in\mathcal{A}}\;\frac{1}{N}\sum_{n=1}^{N}\mathrm{Dice}\big(a(x_n),y_n\big)-\lambda\,\Omega(a),
  \label{eq:objective}
\end{equation}
where $\Omega(a)$ denotes the complexity of $a$, which is measured by the magnitude of its coefficients, and $\lambda$ balances accuracy and complexity. The first term rewards accurate masks, while the second term penalizes complex algorithms that are prone to overfitting.

Note that Eq.~\eqref{eq:objective} couples two different problems. The structure of an algorithm is discrete and open-ended, which prevents gradient-based optimization, while the coefficients of its formulas are continuous and can be fitted numerically. Therefore, we first improve the structure with LGR in Section~\ref{sec:refinement}, and then control the complexity of the algorithm with CRS in Section~\ref{sec:length}. The search only uses the training and validation images, and the test set is never accessed. In this way, segmentation knowledge is discovered automatically while remaining interpretable, since each decision can be traced to explicit operators and formulas.

\subsection{LLM-Guided Refinement}
\label{sec:refinement}
Existing program search methods~\citep{cortacero2023evolutionary,romera2024mathematical} typically follow evolutionary computation, where new programs are generated from existing ones by random mutation or an LLM, and those with higher fitness are retained for subsequent evolution. However, the fitness is a single score of the whole program, which ranks different programs but does not indicate which stage of a segmentation algorithm fails. Moreover, numerical constants are searched together with the program structure, making the search inefficient. To address these limitations, we design the LGR that diagnoses an algorithm stage by stage, where the stage that mainly limits its Dice is termed the \textit{failing stage}, and leaves the coefficients to numerical optimization.

Specifically, the LLM first writes an initial algorithm using the operator library $\mathcal{O}$, and LGR then improves it over multiple rounds. As shown in Fig.~\ref{fig:framework}, each round consists of four steps, \textit{i.e.}, diagnose, revise, fit, and verify. The diagnose step locates the failing stage among the evidence, region, and adjustment stages of the algorithm, by measuring the Dice lost at each of them. The \textit{evidence error} is the gap between a perfect mask and the best region that can be obtained from the evidence map, which remains even if this region is always selected. The \textit{region error} is the gap between the best region and the selected one, which appears when the region formula ranks another region higher, and is zero when only one region is produced. The \textit{adjustment error} is the Dice decrease from the selected region to the final mask, which becomes negative when the boundary is improved. These three errors sum up to the total Dice loss of an image. For the example in Fig.~\ref{fig:framework}, the evidence stage provides an accurate region, but the region stage selects another one that misses a large part of the lesion. Therefore, the region stage is the failing stage, and refining the contour in the adjustment stage cannot recover the lost Dice.

In the revise step, the LLM edits the operators and formulas of the failing stage. To determine this stage for the whole dataset, the LLM considers the three errors averaged over all images, the failure cases that reveal which information is missing, and the edits rejected in previous rounds that suggest whether a stage can be further improved. Each edit adds, replaces, or removes operators and features as open-ended code, which is not restricted to a predefined function library. In the fit step, the coefficients of the edited algorithm are fitted by numerical optimization, allowing the LLM to focus on interpreting failure cases. In the verify step, we compare the Dice of the algorithms before and after editing, which is estimated by cross-validation on $\mathcal{D}_{\rm tr}$. The edited algorithm is accepted only if it achieves a higher Dice, and is otherwise recorded as a rejected edit for the following rounds. In this way, each edit targets the failing stage and is preserved only when it generalizes to images that are not used to fit the coefficients.

\subsection{Complexity-Regularized Selection}
\label{sec:length}
Iterative refinement tends to add terms that bring only marginal gains, which makes the discovered algorithm harder to interpret and prone to overfitting. To address this issue, we introduce the CRS that regularizes the complexity of the algorithm, where a formula term takes effect only when its accuracy gain outweighs the complexity it adds. Specifically, each formula in the refined algorithm is a weighted sum of $J$ terms, where a term applies simple functions to the features, such as $\tanh(\textit{edge})$ or $\textit{edge}\times\textit{contrast}$. Let $\boldsymbol{\phi}(x_n)$ denote the normalized terms computed on image $x_n$, and $\boldsymbol{w}\in\mathbb{R}^{J}$ denote their coefficients. The predicted evidence map is $\sigma\big(\boldsymbol{w}^{\top}\boldsymbol{\phi}(x_n)\big)$, where $\sigma$ is the sigmoid function, or the softmax function for multiple classes. We then formulate the fitting of coefficients and the selection of terms as a joint optimization problem:
\begin{equation}
  \boldsymbol{w}^{\star}=\mathop{\arg\min}_{\boldsymbol{w}\in\mathbb{R}^{J}}\;\frac{1}{N}\sum_{n=1}^{N}\Big[
  \mathcal{L}_{\rm ce}\big(\sigma(\boldsymbol{w}^{\top}\boldsymbol{\phi}(x_n)),y_n\big)
  +\alpha\,\mathcal{L}_{\rm dice}\big(\sigma(\boldsymbol{w}^{\top}\boldsymbol{\phi}(x_n)),y_n\big)\Big]
  +\lambda\sum_{j=1}^{J}w_j^2,
  \label{eq:length}
\end{equation}
where $\mathcal{L}_{\rm ce}$ and $\mathcal{L}_{\rm dice}$ denote the cross-entropy and Dice losses balanced by $\alpha$, and $\lambda$ controls the strength of the regularization~\citep{hoerl1970ridge}. For the formula that ranks regions, the two losses are replaced by the expected Dice loss of the selected region. The last term corresponds to $\lambda\,\Omega(a)$ in Eq.~\eqref{eq:objective}, where the complexity added by the $j$-th term is measured by $w_j^2$. Since all terms are normalized to the same scale, an algorithm becomes complex when it assigns large coefficients to many terms, and its prediction is then sensitive to small variations of the features.

To explain how the terms are selected, let $\mathcal{L}(\boldsymbol{w})$ denote the segmentation loss in Eq.~\eqref{eq:length}. The optimal coefficients satisfy $2\lambda\lvert w_j^{\star}\rvert=\lvert\partial\mathcal{L}/\partial w_j\rvert$, which indicates that the $j$-th term obtains a large coefficient only when it can reduce the segmentation loss sufficiently. In contrast, the terms with marginal gains are suppressed toward zero, without determining manually which operators to remove. We solve Eq.~\eqref{eq:length} by L-BFGS~\citep{liu1989limited}, and determine $\lambda$ by cross-validation on $\mathcal{D}_{\rm tr}$. In this way, CRS balances the accuracy and the complexity of an algorithm by a single hyperparameter, and its influence is analyzed in Section~\ref{sec:formula_length}.

\section{Experiments}
\label{sec:experiments}
\subsection{Datasets and Implementation}
\noindent\textbf{Datasets.} To verify the effectiveness of the proposed \method{}, we conduct comprehensive evaluations on three public datasets of different modalities. \textbf{BUSI}~\citep{al2020dataset} is a breast ultrasound dataset with 780 images, where we adopt the 647 images with lesions for segmentation. \textbf{DSB 2018}~\citep{caicedo2019nucleus} comprises 670 microscopy images with diverse staining and imaging conditions, where all nuclei are merged as foreground. \textbf{m2caiSeg}~\citep{maqbool2020m2caiseg} contains 307 laparoscopic images with pixel-level annotations. We merge different tools into one class and evaluate five classes, \textit{i.e.}, instrument, liver, fat, gallbladder, and upper wall. BUSI and DSB 2018 are randomly split into training, validation, and test sets as 7:1:2, resulting in 452/64/131 and 469/66/135 images, respectively. For m2caiSeg, we follow the official split with 245 training and 62 test images. Since this split does not provide a validation set, 39 training images from separate surgical scenes are held out to select the baseline models, while \method{} relies on cross-validation over the surgical scenes of the training set.

\noindent\textbf{Implementation Details.} We perform all experiments on a workstation equipped with NVIDIA H20 GPUs and an Intel Xeon Platinum 8558P CPU. The deep networks are implemented with PyTorch 2.7.1 and trained on the GPU, while \method{} requires only the CPU to run its algorithms. We adopt Claude Opus 5.6 as the LLM of \method{}, and the refinement stops when further edits no longer improve the cross-validated Dice. For CRS, the penalty $\lambda$ of each formula is selected by cross-validation on the training set, which ranges from $1\times10^{-3}$ to $4\times10^{-3}$ for BUSI and from $1\times10^{-5}$ to $1\times10^{-4}$ for DSB 2018, and is set to $1\times10^{-3}$ for m2caiSeg. More details of the search are provided in Appendix~\ref{app:search}. For fair comparisons, all networks are trained from scratch with the same configuration. The input images are resized to $256\times256$. We apply the Adam optimizer with a fixed learning rate of $1\times10^{-4}$, and supervise the networks with the combination of cross-entropy loss and Dice loss. The batch size and the training epoch are set to 8 and 200, respectively. The checkpoint with the best validation Dice is used for testing. We adopt a compact U-Net with channels from 32 to 512. For Kartezio, we follow its original setting with 30 nodes and 20,000 iterations, and select the best of five independent runs according to the Dice on the validation set, which reduces the influence of the randomness in evolution.

For the few-shot settings, we sample 1, 3, and 5 images from the training set with five random seeds, and all methods use the same images. The networks are trained for 4,000 iterations without a validation set, where FAMNet and C-Graph load the pretrained backbones following their original designs. The latency is measured on a single CPU thread, including the resizing of inputs and outputs.

\noindent\textbf{Evaluation Metrics.} We adopt Dice and intersection over union (IoU) to quantify the region overlap, and the 95th-percentile Hausdorff distance (HD95) to evaluate the boundary accuracy. All predictions are resized to the size of the annotations before evaluation. For an empty prediction, HD95 is set to the length of the image diagonal. For m2caiSeg, each class is evaluated on the images where it covers at least 0.2\% of the field of view, and we report the average over the five classes. Except for HD95, higher scores for these metrics indicate better segmentation quality of the compared methods.

\subsection{Comparison with State-of-the-Art Methods}
\label{sec:sota}
\begin{table}[t]
  \centering\small
  \setlength{\tabcolsep}{4pt}
  \caption{\textbf{Comparison on binary segmentation.} Dice and IoU are reported in \%, and HD95 in pixels. The latency per image is measured on a single CPU thread. The best and second-best results are in \textbf{bold} and \underline{underlined}.}
  \label{tab:binary}
  \resizebox{\linewidth}{!}{%
  \begin{tabular}{lccccccccc}
    \toprule
    \multirow{2}{*}{Method} & \multirow{2}{*}{Params (M)} & \multicolumn{4}{c}{BUSI} & \multicolumn{4}{c}{DSB 2018} \\
    \cmidrule(lr){3-6}\cmidrule(lr){7-10}
    & & Dice $\uparrow$ & IoU $\uparrow$ & HD95 $\downarrow$ & Latency (ms) & Dice $\uparrow$ & IoU $\uparrow$ & HD95 $\downarrow$ & Latency (ms) \\
    \midrule
    U-Net~\citep{ronneberger2015u} & 7.76 & 66.83 & 55.45 & 105.16 & 229 & 86.98 & 79.31 & 23.88 & 221 \\
    UNeXt~\citep{valanarasu2022unext} & 1.47 & 64.22 & 54.15 & 126.29 & 65 & 85.60 & 77.69 & 24.53 & 59 \\
    nnU-Net~\citep{isensee2021nnu} & 33.47 & 67.19 & 56.45 & 98.29 & 301 & \underline{88.58} & \underline{81.40} & 20.42 & 274 \\
    TransUNet~\citep{chen2024transunet} & 105.32 & \underline{69.50} & \underline{59.59} & \underline{86.77} & 727 & 88.21 & 80.74 & 21.15 & 682 \\
    U-KAN~\citep{li2025ukan} & 6.36 & 68.04 & 58.95 & 98.86 & 173 & 88.26 & 80.73 & 21.92 & 165 \\
    U-Mamba~\citep{ma2024umamba} & 47.51 & 62.12 & 51.42 & 119.85 & 461 & 86.94 & 79.11 & 22.83 & 454 \\
    U-RWKV~\citep{ye2025urwkv} & 3.00 & 66.89 & 56.46 & 97.63 & 207 & 88.52 & 81.35 & \textbf{19.41} & 200 \\
    \midrule
    Kartezio~\citep{cortacero2023evolutionary} & -- & 37.72 & 26.29 & 201.45 & 10 & 84.95 & 77.28 & 22.57 & 6 \\
    \midrule
    \rowcolor{highlight}\method{} (Ours) & -- & \textbf{70.03} & \textbf{60.63} & \textbf{85.70} & 32 & \textbf{88.61} & \textbf{81.52} & \underline{19.90} & 15 \\
    \bottomrule
  \end{tabular}}
\end{table}

\begin{table}[t]
  \centering\small
  \setlength{\tabcolsep}{2.6pt}
  \caption{\textbf{Comparison on multi-class segmentation of m2caiSeg.} Metrics and highlighting follow Table~\ref{tab:binary}, and the average is calculated over the five classes of organs, tissues, and instruments.}
  \label{tab:multiclass}
  \resizebox{\linewidth}{!}{%
  \begin{tabular}{l*{19}{c}}
    \toprule
    \multirow{2}{*}{Method} & \multicolumn{3}{c}{Average} & \multicolumn{3}{c}{Instrument} & \multicolumn{3}{c}{Liver} & \multicolumn{3}{c}{Fat} & \multicolumn{3}{c}{Gallbladder} & \multicolumn{3}{c}{Upper wall} & Latency \\
    \cmidrule(lr){2-4}\cmidrule(lr){5-7}\cmidrule(lr){8-10}\cmidrule(lr){11-13}\cmidrule(lr){14-16}\cmidrule(lr){17-19}
     & Dice & IoU & HD95 & Dice & IoU & HD95 & Dice & IoU & HD95 & Dice & IoU & HD95 & Dice & IoU & HD95 & Dice & IoU & HD95 & (ms) \\
    \midrule
    U-Net~\citep{ronneberger2015u} & 65.05 & 54.04 & 117.49 & 75.16 & 65.23 & 118.55 & 82.68 & 72.89 & 75.73 & 65.21 & 50.52 & 125.58 & 72.63 & 59.12 & 114.82 & 29.59 & 22.44 & \underline{152.79} & 233 \\
    UNeXt~\citep{valanarasu2022unext} & 65.21 & 54.45 & 131.73 & 74.40 & 63.73 & 140.64 & 82.93 & 73.38 & 70.23 & 62.04 & 47.55 & 111.30 & 70.23 & 57.49 & 115.37 & 36.42 & 30.09 & 221.13 & 68 \\
    nnU-Net~\citep{isensee2021nnu} & \underline{68.65} & \underline{59.20} & \textbf{109.98} & \underline{79.13} & \textbf{71.43} & \textbf{102.63} & \textbf{85.77} & \textbf{78.19} & \textbf{60.43} & \underline{69.30} & \underline{55.76} & 107.61 & \underline{73.28} & \underline{61.65} & 101.45 & 35.79 & 28.99 & 177.79 & 285 \\
    TransUNet~\citep{chen2024transunet} & 67.96 & 57.76 & 132.27 & \textbf{79.54} & \underline{70.26} & 121.48 & 85.09 & \underline{76.34} & 63.88 & 68.38 & 55.10 & 105.90 & 72.85 & 59.81 & 114.21 & 33.94 & 27.29 & 255.90 & 694 \\
    U-KAN~\citep{li2025ukan} & 66.40 & 56.12 & 138.71 & 75.32 & 65.98 & 125.88 & 84.24 & 75.38 & \underline{62.31} & 61.04 & 47.04 & 114.35 & 72.85 & 59.95 & 120.14 & \underline{38.53} & \underline{32.23} & 270.86 & 174 \\
    U-Mamba~\citep{ma2024umamba} & 65.78 & 54.62 & \underline{110.40} & 74.61 & 63.90 & 127.31 & 83.46 & 73.57 & 69.70 & 64.40 & 49.82 & 121.63 & 71.20 & 57.91 & \underline{92.50} & 35.25 & 27.92 & \textbf{140.86} & 463 \\
    U-RWKV~\citep{ye2025urwkv} & 67.25 & 56.84 & 130.02 & 78.93 & 69.37 & 122.74 & 84.27 & 75.04 & 68.18 & 67.20 & 53.05 & \textbf{97.16} & 71.86 & 58.53 & 114.37 & 34.00 & 28.22 & 247.64 & 212 \\
    \midrule
    Kartezio~\citep{cortacero2023evolutionary} & 31.47 & 21.36 & 189.19 & 47.31 & 34.45 & 263.94 & 44.45 & 29.87 & 97.69 & 37.25 & 25.21 & 159.51 & 11.67 & 6.37 & 197.39 & 16.69 & 10.88 & 227.42 & 37 \\
    \midrule
    \rowcolor{highlight}\method{} (Ours) & \textbf{70.21} & \textbf{60.26} & 145.96 & 76.87 & 67.33 & \underline{115.67} & \underline{85.16} & 75.85 & 73.82 & \textbf{73.49} & \textbf{60.29} & \underline{99.44} & \textbf{76.32} & \textbf{64.07} & \textbf{91.76} & \textbf{39.22} & \textbf{33.76} & 349.09 & 21 \\
    \bottomrule
  \end{tabular}}
\end{table}

\noindent\textbf{Binary Segmentation.} We begin by comparing \method{} with deep networks and Kartezio on binary segmentation, as reported in Table~\ref{tab:binary}. Among the deep networks, TransUNet~\citep{chen2024transunet} achieves the best Dice on BUSI, while nnU-Net~\citep{isensee2021nnu} performs best on DSB 2018. Kartezio~\citep{cortacero2023evolutionary} also evolves programs of classical operators. It obtains 84.95\% Dice on nuclei, but drops to 37.72\% on breast ultrasound, suggesting that random mutations over a fixed function library are insufficient for lesions with blurred boundaries. By contrast, our \method{} achieves the best Dice on both datasets. On BUSI, it reaches 70.03\% Dice and 60.63\% IoU, surpassing TransUNet by 0.53\% and 1.04\%, respectively. On DSB 2018, it performs on par with nnU-Net with 88.61\% Dice, and obtains the second-best HD95 of 19.90. More notably, \method{} requires only 32 ms and 15 ms per image on a single CPU thread, which is 22.7$\times$ faster than TransUNet on BUSI and 18.3$\times$ faster than nnU-Net on DSB 2018. These results confirm that algorithms composed of classical operators can reach the accuracy of deep networks without network weights.

\noindent\textbf{Multi-Class Segmentation.} We further evaluate all methods on m2caiSeg to verify the capability of distinguishing multiple organs and instruments. As shown in Table~\ref{tab:multiclass}, \method{} achieves the best average Dice of 70.21\% and IoU of 60.26\%, outperforming the second-best nnU-Net by 1.56\% and 1.06\%, respectively. In particular, it brings 4.19\% and 3.04\% Dice improvements on fat and gallbladder. For the instrument and liver, the best networks remain superior with 2.67\% and 0.61\% higher Dice. Moreover, the average HD95 of \method{} is higher than that of nnU-Net, which is mainly caused by the upper wall, a class where the Dice of all methods is below 40\%. Kartezio evolves one program for each class and obtains only 31.47\% average Dice, while \method{} scores all classes jointly and requires 21 ms per image.

\begin{figure}[!t]
  \centering
  \includegraphics[width=\linewidth]{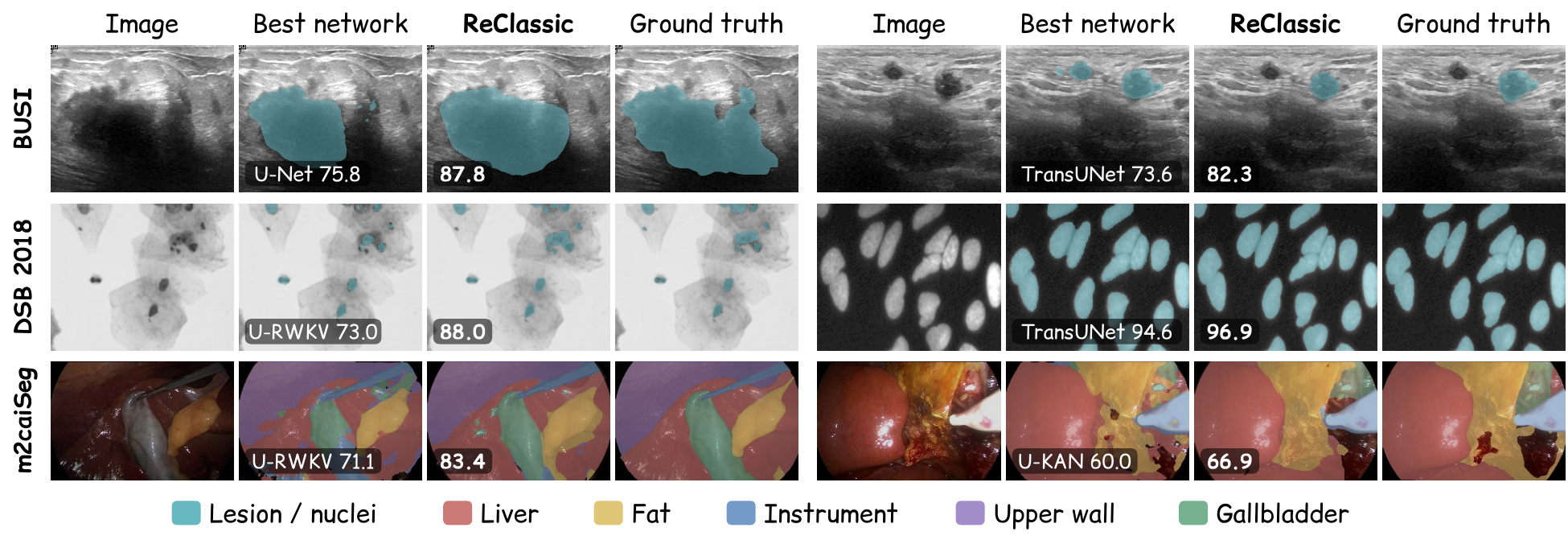}
  \caption{\textbf{Qualitative comparison of \method{} and deep networks.} The number on each prediction is its Dice (\%) on the whole image, averaged over the annotated classes for m2caiSeg. Best network denotes the network with the highest Dice on each image, and for m2caiSeg it is chosen among the best networks of the individual classes. The cases are selected from those where \method{} outperforms all networks, in at least one class for m2caiSeg. Images of DSB 2018 are cropped to show the differences between the two predictions clearly.}
  \label{fig:qualitative}
\end{figure}

\noindent\textbf{Qualitative Results.} Fig.~\ref{fig:qualitative} presents the qualitative comparison with the strongest network of each case. For breast ultrasound, U-Net covers only part of the lesion and TransUNet also segments a neighboring dark region, while \method{} obtains a single complete region close to the annotation. For nuclei, \method{} recovers dark nuclei missed by U-RWKV and avoids the enlarged boundaries of TransUNet. For laparoscopic images, U-RWKV labels part of the gallbladder as an instrument, and U-KAN produces scattered regions. In contrast, \method{} preserves the regions of adjacent organs, although small false positives remain around specular highlights. More visual comparisons on the three datasets are provided in Appendix~\ref{app:visual}.

\subsection{Comparison under Few-Shot Settings}
\label{sec:fewshot}
\begin{table}[!t]
  \centering\small
  \setlength{\tabcolsep}{4pt}
  \caption{\textbf{Comparison under few-shot settings.} Each result is the mean and standard deviation over five random seeds, where all methods use the same annotated images. FAMNet and C-Graph adopt pretrained backbones following their original settings. Highlighting follows Table~\ref{tab:binary}.}
  \label{tab:fewshot}
  \resizebox{\linewidth}{!}{%
  \begin{tabular}{lccccccccc}
    \toprule
    \multirow{2}{*}{Method} & \multicolumn{3}{c}{BUSI} & \multicolumn{3}{c}{DSB 2018} & \multicolumn{3}{c}{m2caiSeg} \\
    \cmidrule(lr){2-4}\cmidrule(lr){5-7}\cmidrule(lr){8-10}
    & 1-shot & 3-shot & 5-shot & 1-shot & 3-shot & 5-shot & 1-shot & 3-shot & 5-shot \\
    \midrule
    \multicolumn{10}{l}{\textit{Dice (\%) $\uparrow$}} \\
    \midrule
    U-Net~\citep{ronneberger2015u} & 4.85$\pm$8.66 & 18.47$\pm$11.75 & 24.85$\pm$7.06 & \underline{63.59}$\pm$3.01 & 64.90$\pm$10.26 & 69.82$\pm$1.25 & 28.70$\pm$8.01 & 35.18$\pm$8.93 & 44.60$\pm$1.92 \\
    UNeXt~\citep{valanarasu2022unext} & 6.29$\pm$8.31 & 20.26$\pm$8.56 & 24.45$\pm$5.15 & 57.89$\pm$5.00 & 57.61$\pm$9.67 & 65.92$\pm$4.22 & 23.05$\pm$7.62 & 30.71$\pm$7.39 & 36.86$\pm$3.59 \\
    nnU-Net~\citep{isensee2021nnu} & \underline{18.00}$\pm$9.24 & 24.65$\pm$5.47 & 26.76$\pm$4.78 & 60.61$\pm$4.51 & 64.59$\pm$3.99 & 64.15$\pm$7.34 & \underline{28.83}$\pm$6.47 & 36.06$\pm$8.09 & 43.20$\pm$3.31 \\
    TransUNet~\citep{chen2024transunet} & 10.85$\pm$12.19 & 23.62$\pm$8.53 & 28.05$\pm$10.70 & 56.47$\pm$8.29 & 57.37$\pm$14.99 & 67.21$\pm$2.77 & 26.85$\pm$4.07 & 33.47$\pm$8.91 & 43.18$\pm$4.52 \\
    U-KAN~\citep{li2025ukan} & 8.01$\pm$4.60 & 16.66$\pm$5.40 & 19.35$\pm$3.77 & 55.96$\pm$5.26 & 52.46$\pm$10.73 & 57.20$\pm$6.61 & 21.53$\pm$7.72 & 26.89$\pm$8.77 & 33.55$\pm$5.12 \\
    U-Mamba~\citep{ma2024umamba} & 0.72$\pm$0.78 & 4.67$\pm$6.48 & 10.67$\pm$4.68 & 44.37$\pm$4.01 & 57.80$\pm$5.73 & 62.50$\pm$5.61 & 16.68$\pm$5.10 & 24.74$\pm$7.71 & 32.39$\pm$4.11 \\
    U-RWKV~\citep{ye2025urwkv} & 6.47$\pm$4.32 & 8.44$\pm$5.20 & 14.33$\pm$6.96 & 57.74$\pm$7.55 & 58.31$\pm$16.98 & 66.94$\pm$2.02 & 18.45$\pm$6.63 & 27.08$\pm$9.48 & 36.65$\pm$4.52 \\
    \midrule
    FAMNet~\citep{bo2025famnet} & 12.57$\pm$12.95 & \underline{35.24}$\pm$13.26 & \underline{47.75}$\pm$3.72 & 54.54$\pm$5.66 & 62.12$\pm$5.52 & 61.72$\pm$5.37 & 24.30$\pm$9.39 & \underline{39.89}$\pm$10.29 & \underline{51.81}$\pm$4.78 \\
    C-Graph~\citep{bo2026contrastive} & 11.44$\pm$5.42 & 27.79$\pm$5.93 & 35.39$\pm$5.38 & 41.78$\pm$4.49 & 55.60$\pm$3.71 & 61.30$\pm$3.60 & 20.99$\pm$6.60 & 29.32$\pm$9.19 & 38.98$\pm$6.07 \\
    \midrule
    Kartezio~\citep{cortacero2023evolutionary} & 5.70$\pm$8.54 & 17.77$\pm$3.64 & 22.32$\pm$4.99 & 59.98$\pm$11.75 & \textbf{70.15}$\pm$8.02 & \underline{75.06}$\pm$5.62 & 16.50$\pm$3.85 & 27.72$\pm$7.85 & 35.59$\pm$5.65 \\
    \midrule
    \rowcolor{highlight}\method{} (Ours) & \textbf{25.85}$\pm$22.17 & \textbf{42.92}$\pm$7.81 & \textbf{48.86}$\pm$6.20 & \textbf{65.42}$\pm$4.66 & \underline{69.40}$\pm$8.60 & \textbf{76.23}$\pm$3.47 & \textbf{33.06}$\pm$7.35 & \textbf{40.57}$\pm$9.46 & \textbf{51.91}$\pm$4.28 \\
    \midrule
    \multicolumn{10}{l}{\textit{IoU (\%) $\uparrow$}} \\
    \midrule
    U-Net~\citep{ronneberger2015u} & 2.98$\pm$5.38 & 12.48$\pm$8.33 & 17.78$\pm$5.25 & \underline{53.48}$\pm$2.68 & 53.58$\pm$10.44 & 58.70$\pm$1.85 & \underline{19.12}$\pm$6.34 & 24.74$\pm$8.12 & 32.71$\pm$2.25 \\
    UNeXt~\citep{valanarasu2022unext} & 3.72$\pm$5.13 & 12.94$\pm$6.00 & 15.96$\pm$3.56 & 47.94$\pm$4.46 & 46.50$\pm$10.01 & 54.29$\pm$5.06 & 14.80$\pm$5.66 & 20.57$\pm$6.16 & 25.23$\pm$3.21 \\
    nnU-Net~\citep{isensee2021nnu} & \underline{11.03}$\pm$6.46 & 15.35$\pm$4.34 & 17.00$\pm$3.82 & 50.11$\pm$4.49 & 53.46$\pm$4.78 & 53.40$\pm$8.15 & 18.79$\pm$4.78 & 24.89$\pm$7.40 & 31.33$\pm$2.72 \\
    TransUNet~\citep{chen2024transunet} & 6.71$\pm$7.79 & 16.07$\pm$6.24 & 19.61$\pm$8.16 & 45.15$\pm$8.82 & 46.29$\pm$14.76 & 55.87$\pm$4.21 & 17.98$\pm$3.06 & 23.58$\pm$7.43 & 31.68$\pm$4.63 \\
    U-KAN~\citep{li2025ukan} & 4.50$\pm$2.74 & 10.02$\pm$3.81 & 11.63$\pm$2.55 & 44.62$\pm$4.48 & 39.31$\pm$9.76 & 43.57$\pm$6.72 & 13.34$\pm$5.44 & 17.83$\pm$7.02 & 22.57$\pm$4.40 \\
    U-Mamba~\citep{ma2024umamba} & 0.38$\pm$0.42 & 2.83$\pm$4.10 & 6.55$\pm$2.95 & 33.23$\pm$2.85 & 45.52$\pm$6.10 & 50.07$\pm$6.18 & 10.13$\pm$3.41 & 16.03$\pm$5.99 & 21.70$\pm$3.37 \\
    U-RWKV~\citep{ye2025urwkv} & 3.65$\pm$2.53 & 5.15$\pm$3.31 & 9.00$\pm$4.65 & 45.97$\pm$7.17 & 46.97$\pm$15.70 & 55.23$\pm$3.49 & 11.48$\pm$4.44 & 18.49$\pm$7.67 & 25.86$\pm$3.69 \\
    \midrule
    FAMNet~\citep{bo2025famnet} & 8.75$\pm$9.03 & \underline{26.22}$\pm$10.89 & \underline{35.97}$\pm$3.54 & 42.71$\pm$5.39 & 49.35$\pm$4.66 & 49.16$\pm$4.68 & 15.70$\pm$6.60 & \underline{28.75}$\pm$9.75 & \underline{39.57}$\pm$5.27 \\
    C-Graph~\citep{bo2026contrastive} & 7.07$\pm$3.52 & 18.98$\pm$4.21 & 24.86$\pm$4.31 & 31.07$\pm$4.92 & 42.19$\pm$4.83 & 48.40$\pm$4.94 & 13.17$\pm$4.22 & 19.79$\pm$7.23 & 27.63$\pm$5.57 \\
    \midrule
    Kartezio~\citep{cortacero2023evolutionary} & 3.82$\pm$5.78 & 11.97$\pm$2.98 & 14.90$\pm$3.82 & 49.98$\pm$11.61 & \textbf{61.01}$\pm$9.44 & \underline{66.14}$\pm$5.76 & 10.50$\pm$2.70 & 18.92$\pm$6.40 & 25.42$\pm$5.45 \\
    \midrule
    \rowcolor{highlight}\method{} (Ours) & \textbf{20.38}$\pm$18.53 & \textbf{33.58}$\pm$6.32 & \textbf{38.94}$\pm$5.65 & \textbf{56.76}$\pm$5.02 & \underline{60.13}$\pm$9.42 & \textbf{67.41}$\pm$3.84 & \textbf{22.84}$\pm$5.82 & \textbf{30.01}$\pm$9.11 & \textbf{40.22}$\pm$4.42 \\
    \midrule
    \multicolumn{10}{l}{\textit{HD95 $\downarrow$}} \\
    \midrule
    U-Net~\citep{ronneberger2015u} & 426.09$\pm$179.86 & 239.28$\pm$36.99 & 234.80$\pm$52.60 & 60.44$\pm$13.08 & 50.17$\pm$25.05 & \underline{39.76}$\pm$5.20 & 177.06$\pm$4.36 & 169.52$\pm$9.55 & 169.31$\pm$7.17 \\
    UNeXt~\citep{valanarasu2022unext} & 325.44$\pm$116.44 & 249.11$\pm$15.00 & 245.74$\pm$31.95 & 61.20$\pm$8.28 & 63.45$\pm$33.13 & 54.22$\pm$17.42 & 186.58$\pm$9.29 & 177.88$\pm$8.04 & 177.47$\pm$5.64 \\
    nnU-Net~\citep{isensee2021nnu} & 252.08$\pm$11.64 & 261.86$\pm$15.88 & 258.46$\pm$26.78 & \underline{53.45}$\pm$18.57 & \underline{45.89}$\pm$10.57 & 49.87$\pm$15.83 & \underline{171.19}$\pm$4.97 & 163.98$\pm$4.83 & 163.55$\pm$9.37 \\
    TransUNet~\citep{chen2024transunet} & 238.04$\pm$32.39 & 213.44$\pm$20.34 & 198.66$\pm$14.02 & \textbf{46.98}$\pm$4.31 & \textbf{45.08}$\pm$12.83 & 43.32$\pm$6.65 & 179.62$\pm$16.98 & 166.62$\pm$11.95 & 162.78$\pm$7.75 \\
    U-KAN~\citep{li2025ukan} & 276.31$\pm$27.38 & 265.48$\pm$20.94 & 258.20$\pm$19.60 & 65.63$\pm$6.79 & 78.24$\pm$17.72 & 78.18$\pm$20.86 & 184.32$\pm$10.27 & 179.87$\pm$8.22 & 178.85$\pm$8.74 \\
    U-Mamba~\citep{ma2024umamba} & 413.30$\pm$189.20 & 304.11$\pm$149.53 & 230.46$\pm$86.49 & 88.56$\pm$11.91 & 53.94$\pm$11.73 & 60.69$\pm$15.59 & \textbf{163.91}$\pm$5.56 & \underline{156.14}$\pm$5.73 & 156.95$\pm$8.72 \\
    U-RWKV~\citep{ye2025urwkv} & 311.41$\pm$31.09 & 286.85$\pm$30.51 & 275.08$\pm$33.14 & 82.81$\pm$18.51 & 74.89$\pm$56.89 & 45.47$\pm$3.43 & 193.11$\pm$7.47 & 185.49$\pm$12.05 & 173.07$\pm$9.07 \\
    \midrule
    FAMNet~\citep{bo2025famnet} & 356.87$\pm$173.50 & \underline{170.85}$\pm$28.84 & \underline{162.46}$\pm$28.32 & 152.03$\pm$3.98 & 100.10$\pm$60.14 & 98.98$\pm$56.35 & 199.51$\pm$56.64 & \textbf{153.64}$\pm$7.02 & \textbf{145.48}$\pm$12.70 \\
    C-Graph~\citep{bo2026contrastive} & \underline{217.48}$\pm$20.80 & 193.02$\pm$22.88 & 194.78$\pm$42.64 & 117.89$\pm$25.33 & 84.75$\pm$14.36 & 78.52$\pm$16.12 & 223.24$\pm$71.61 & 166.94$\pm$26.95 & \underline{156.76}$\pm$11.78 \\
    \midrule
    Kartezio~\citep{cortacero2023evolutionary} & 495.52$\pm$143.35 & 356.50$\pm$98.55 & 307.07$\pm$64.50 & 90.89$\pm$48.87 & 55.49$\pm$29.08 & 44.63$\pm$15.38 & 321.93$\pm$73.35 & 219.99$\pm$32.96 & 210.60$\pm$14.77 \\
    \midrule
    \rowcolor{highlight}\method{} (Ours) & \textbf{194.94}$\pm$55.42 & \textbf{158.96}$\pm$25.70 & \textbf{142.73}$\pm$35.98 & 127.73$\pm$36.75 & 51.17$\pm$23.93 & \textbf{37.98}$\pm$5.26 & 203.42$\pm$23.21 & 209.92$\pm$39.27 & 175.53$\pm$16.07 \\
    \bottomrule
  \end{tabular}}
\end{table}

To evaluate the performance with limited annotations, we compare all methods using 1, 3, and 5 training images, including two few-shot segmentation methods, FAMNet~\citep{bo2025famnet} and C-Graph~\citep{bo2026contrastive}. As illustrated in Table~\ref{tab:fewshot}, the deep networks degrade substantially, where the best 1-shot Dice on BUSI is only 18.00\%. Benefiting from the pretrained backbone, FAMNet performs better on BUSI and m2caiSeg with 3 and 5 images, but remains inferior to Kartezio on DSB 2018. In contrast, \method{} outperforms all seven deep networks in Dice and IoU under every setting, where the Dice increase over the best network reaches 7.85\%, 18.27\%, and 20.81\% on BUSI with 1, 3, and 5 images, respectively. Compared with all methods, \method{} achieves the best Dice and IoU in eight of the nine settings, and is only slightly inferior to Kartezio on DSB 2018 with 3 images, although its margin over FAMNet is small on m2caiSeg with 3 and 5 images. More importantly, the second-best method changes across datasets, while \method{} ranks in the top two on all of them. As a result, it achieves the highest Dice averaged over the three datasets, with 41.44\%, 50.96\%, and 59.00\% under the 1-shot, 3-shot, and 5-shot settings, surpassing the second-best method by 5.63\%, 5.21\%, and 5.24\%, respectively. In terms of HD95, \method{} performs best on BUSI in all settings and on DSB 2018 with 5 images, but is inferior to the networks on m2caiSeg and on DSB 2018 with fewer images, partly because an empty prediction is assigned the length of the image diagonal. The 1-shot Dice on BUSI also varies largely across seeds, since a single image cannot cover the diverse appearance of lesions.

Note that \method{} adopts one general algorithm for all three datasets in these settings, which contains no prior of a specific dataset, and only its coefficients are fitted on the sampled images. We attribute the advantage to this design, since the operators are fixed in advance and do not need to be learned from the limited annotations. With 5 images, \method{} retains 69.8\%, 86.0\%, and 73.9\% of the Dice obtained with the full training set on BUSI, DSB 2018, and m2caiSeg, and the remaining gap partly reflects the benefit of refining the algorithm for each dataset. The detailed protocol, the results of each random seed, and the average results of each class on m2caiSeg are provided in Appendix~\ref{app:fewshot}.

\subsection{Ablation Study}
\label{sec:ablation}
\begin{table}[!t]
  \centering\footnotesize
  \setlength{\tabcolsep}{4pt}
  \renewcommand{\arraystretch}{1.12}
  \caption{\textbf{Ablation study of \method{}.} The components are progressively added to the ablation baseline, where Staged denotes the three-stage algorithm in Section~\ref{sec:search}. Metrics follow Table~\ref{tab:binary}, and the best results are in bold.}
  \label{tab:ablation}
  \begin{tabularx}{\linewidth}{cccc*{9}{>{\centering\arraybackslash}X}}
    \toprule
    & \multirow{2}{*}{Staged} & \multirow{2}{*}{LGR} & \multirow{2}{*}{CRS} & \multicolumn{3}{c}{BUSI} & \multicolumn{3}{c}{DSB 2018} & \multicolumn{3}{c}{m2caiSeg} \\
    \cmidrule(lr){5-7}\cmidrule(lr){8-10}\cmidrule(lr){11-13}
    & & & & Dice $\uparrow$ & IoU $\uparrow$ & HD95 $\downarrow$ & Dice $\uparrow$ & IoU $\uparrow$ & HD95 $\downarrow$ & Dice $\uparrow$ & IoU $\uparrow$ & HD95 $\downarrow$ \\
    \midrule
    1 &  &  &  & 44.28 & 32.39 & 187.37 & 84.63 & 77.02 & 24.90 & 56.57 & 44.38 & 163.67 \\
    2 & \checkmark &  &  & 52.51 & 43.55 & 142.19 & 84.76 & 77.22 & 25.05 & 59.40 & 47.40 & 153.34 \\
    3 & \checkmark & \checkmark &  & 60.68 & 51.24 & 113.39 & 86.62 & 79.49 & 19.95 & 69.22 & 59.04 & 152.81 \\
    \rowcolor{highlight}4 & \checkmark & \checkmark & \checkmark & \textbf{70.03} & \textbf{60.63} & \textbf{85.70} & \textbf{88.61} & \textbf{81.52} & \textbf{19.90} & \textbf{70.21} & \textbf{60.26} & \textbf{145.96} \\
    \bottomrule
  \end{tabularx}
\end{table}
To investigate the effectiveness of each component, we progressively add the three-stage algorithm, LGR, and CRS to the ablation baseline on all three datasets, as shown in Table~\ref{tab:ablation}. In the baseline ($1^{st}$ row), the LLM writes the algorithm only once, and the formula classifies each pixel directly with all available terms. By introducing the three-stage algorithm ($2^{nd}$ row), the Dice increases by 8.23\% and 2.83\% on BUSI and m2caiSeg, while it remains comparable on DSB 2018, since nuclei can be separated by a threshold without further processing of regions. On this basis, LGR refines the algorithm without any penalty on its formulas ($3^{rd}$ row), which further improves the Dice by 8.17\%, 1.86\%, and 9.82\% on BUSI, DSB 2018, and m2caiSeg, respectively. This confirms that locating the failing stage before each edit provides effective guidance for the LLM to improve the algorithm over multiple rounds.

Finally, the complete \method{} fits the formulas with CRS ($4^{th}$ row), and achieves the best performance on all metrics, with a Dice increase of 9.35\%, 1.99\%, and 0.99\% on the three datasets. The improvement is the largest on BUSI, where lesions vary greatly in appearance and the formulas without a penalty are prone to overfitting. Overall, \method{} surpasses the ablation baseline by 25.75\%, 3.98\%, and 13.64\% in Dice, demonstrating that the three components are complementary. The influence of the penalty $\lambda$ in CRS is further analyzed in Section~\ref{sec:formula_length}.

\subsection{Analysis of Discovered Operators}
\label{sec:operators}
\begin{figure}[!t]
  \centering
  \includegraphics[width=\linewidth]{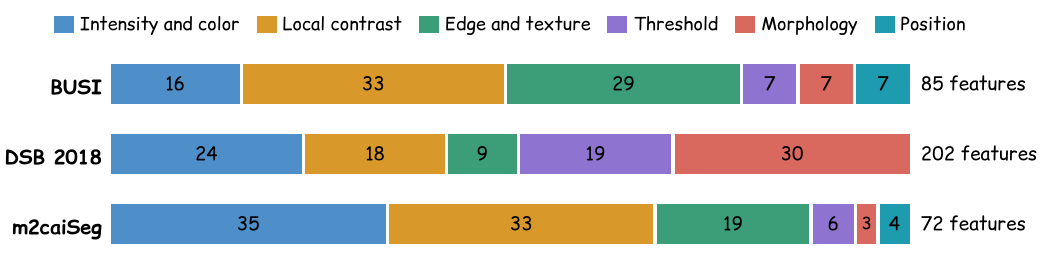}
  \caption{\textbf{Operator statistics of the discovered algorithms.} Each feature is assigned to one family according to the operator that produces it, and the numbers denote the rounded percentage of each family. For DSB 2018, the features are counted over the three formulas for different image types.}
  \label{fig:operators}
\end{figure}
Since each algorithm consists of explicit operators, we can directly analyze which image cues are adopted for each modality. We collect the features introduced by LGR and group them into six families of classical operators, as illustrated in Fig.~\ref{fig:operators}. We observe that the composition of operators varies with the appearance of targets. For breast ultrasound, local contrast and edge and texture features account for 62\% in total, since lesions are mainly distinguished by their dark interiors and surrounding tissues. For microscopy, morphology and threshold features occupy 49\%, which is consistent with nuclei being compact objects on a relatively uniform background. For laparoscopic images, intensity and color features contribute the largest proportion of 35\%, as different organs and instruments exhibit distinct colors. Position features appear in BUSI and m2caiSeg, where the anatomy has a regular layout, but are never used for DSB 2018, where nuclei are randomly distributed. These statistics indicate that LGR adapts the operators to each modality rather than reusing a fixed pipeline, and provide a direct explanation that opaque network weights cannot offer.

\subsection{Analysis of Algorithm Complexity}
\label{sec:formula_length}
\begin{figure}[!t]
  \centering
  \includegraphics[width=0.96\linewidth]{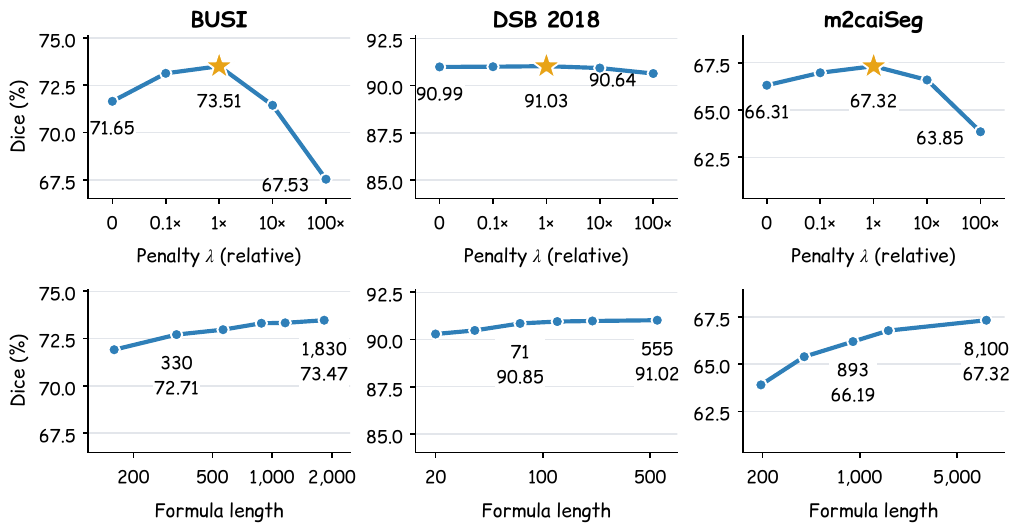}
  \caption{\textbf{Influence of algorithm complexity.} The top row changes the penalty $\lambda$ relative to the selected value, which is marked by the star. The bottom row progressively removes the terms of the formulas, where the two numbers are the formula length and the Dice, and the horizontal axis is in log scale. All results are the Dice from cross-validation on the training set.}
  \label{fig:length}
\end{figure}
The penalty $\lambda$ controls the trade-off between accuracy and complexity. To investigate its influence, we scale the selected $\lambda$ by different factors and report the Dice from cross-validation on the training set in the top row of Fig.~\ref{fig:length}. Without the penalty, the Dice decreases by 1.86\%, 0.04\%, and 1.01\% on BUSI, DSB 2018, and m2caiSeg, respectively, since the coefficients overfit the training images. When the penalty is 100 times stronger, the Dice decreases by 5.98\%, 0.39\%, and 3.47\%, because informative terms are also suppressed. The Dice changes by at most 0.38\% when $\lambda$ is reduced by 10 times, indicating that \method{} is not sensitive to a precise value of $\lambda$.

We further analyze how many terms are required by an algorithm. Specifically, we estimate the loss increase caused by removing the $j$-th term as $\Delta_j=w_j^2/\big(2[\boldsymbol{H}^{-1}]_{jj}\big)$~\citep{hassibi1992second}, where $\boldsymbol{H}$ is the Hessian matrix of the regularized loss. We then progressively remove the terms with the smallest increase relative to their length, and refit the remaining coefficients. As shown in the bottom row of Fig.~\ref{fig:length}, the Dice first remains stable and then decreases as the formula becomes shorter. For example, the length can be reduced by 82.0\%, 87.2\%, and 89.0\% on BUSI, DSB 2018, and m2caiSeg with a Dice decrease of only 0.76\%, 0.17\%, and 1.13\%, respectively. In particular, a formula with only 20 symbols still achieves 90.29\% Dice on DSB 2018. By contrast, shortening the formula on m2caiSeg to 195 symbols leads to a 3.42\% decrease, since distinguishing five classes requires more cues than separating nuclei from the background. These results indicate that an algorithm can be further shortened when a concise formula is preferred.

\section{Conclusion}
\label{sec:conclusion}
In this work, we revisit classical operators in the LLM era and propose \method{}, an LLM-guided segmentation framework that formulates this task as algorithm search over their compositions. The framework integrates an LGR that locates the failing stage of an algorithm and guides the LLM to revise it, while leaving the coefficients to numerical optimization, and a CRS that suppresses the formula terms whose accuracy gain cannot outweigh the complexity they add. Extensive experiments on ultrasound, microscopy, and laparoscopic images demonstrate that \method{} achieves competitive or superior Dice compared with deep networks, and the highest average Dice under few-shot settings, while requiring neither neural networks nor LLM calls at inference. Further analysis reveals that each modality relies on different operators, and that most formula terms can be removed with a limited loss of accuracy. These findings suggest that classical operators were constrained not only by their expressiveness, but also by manual exploration, and can return as a practical complement to deep networks.

\bibliographystyle{plainnat}
\bibliography{references}

\clearpage
\beginappendix
\section{Discovered Algorithms}
\label{app:programs}
We describe the algorithms evaluated in Tables~\ref{tab:binary} and~\ref{tab:multiclass}. All algorithms are implemented by the LLM in Python with NumPy and OpenCV only, and their statistics are summarized in Table~\ref{tab:programs}. For clarity, we present the main steps of each algorithm as follows, while the complete code and all fitted coefficients are released together with this paper to support reproduction.

\begin{table}[!htb]
  \centering\small
  \setlength{\tabcolsep}{6pt}
  \caption{\textbf{Statistics of the discovered algorithms.} The length is the number of features and functions in all formulas, and the coefficients include the bias terms. The latency per image is measured on a single CPU thread.}
  \label{tab:programs}
  \resizebox{\linewidth}{!}{%
  \begin{tabular}{lccccc}
    \toprule
    Dataset & Formulas & Features & Coefficients & Length & Latency (ms) \\
    \midrule
    BUSI & 5 pixel, 1 region, 1 boundary & 85 & 1,350 & 1,830 & 32 \\
    DSB 2018 & 1 for each of 3 image types & 202 & 385 & 555 & 15 \\
    m2caiSeg & 1 for each of 6 classes & 72 & 3,138 & 8,100 & 21 \\
    \bottomrule
  \end{tabular}}
\end{table}

\noindent\textbf{BUSI.} The algorithm first builds an evidence map that indicates how likely each pixel belongs to a lesion, where four formulas target small, large, dark, and bright lesions, and the fifth formula merges them. Candidate regions are then generated from this map, ranked by a region formula, and refined by redrawing their contours and applying local Otsu thresholds around the selected region.

\noindent\begin{minipage}{\linewidth}
\begin{lstlisting}
def segment_busi(gray):
    g = median_blur(resize(gray, width=256), 5)
    F = pixel_features(g)                      # 74 coarse and 11 fine features
    M = matched_filters(F)                     # brightness, texture at nearby positions
    E = [sigmoid(w_k @ terms(F, M)) for k in ("small", "large", "dark", "bright")]
    P = sigmoid(w_5 @ terms(F, context(E)))    # merged evidence map
    C = regions(P, levels=12)                  # connected regions at 12 thresholds
    s = region_score(C, P, g)                  # 15 features of each region
    C += redraw_contours(top(C, s, 5), g)      # polar dynamic programming
    s = region_score(C, P, g)
    m = fuse(C, s)                             # average of regions weighted by score
    return refine_boundary(m, local_otsu(g, m))
\end{lstlisting}
\end{minipage}

\noindent\textbf{DSB 2018.} The algorithm distinguishes fluorescence, stained, and grayscale images by saturation and brightness, and applies one formula to each type. Since nuclei are small and numerous, each pixel is scored directly by the formula without generating candidate regions.

\noindent\begin{minipage}{\linewidth}
\begin{lstlisting}
def segment_dsb(image):
    k = image_type(image)                      # saturation and median brightness
    z = signal(image, k)                       # gray level or optical density
    t = otsu(z)
    z = (z - background(z, t)) / (foreground(z, t) - background(z, t))
    F = pixel_features(z)                      # computed at 1, 1/2 and 1/4 resolution
    s = w[k] @ terms(F) + b[k]
    m = resize(s, image.shape) > cut[k]
    return fill_holes(m) if k == "stained" else m
\end{lstlisting}
\end{minipage}

\noindent\textbf{m2caiSeg.} The algorithm detects the circular field of view and normalizes its radius. Six formulas score the five classes and the background jointly, where the products of 28 key features describe combinations of cues, such as low saturation together with straight lines for instruments.

\noindent\begin{minipage}{\linewidth}
\begin{lstlisting}
def segment_m2cai(image):
    x, r = field_of_view(image)                # center and radius of the endoscope view
    I = resize(image, radius=56)
    F = pixel_features(I)                      # 72 features
    Q = pairwise_products(F[key])              # 378 products of 28 key features
    P = softmax(W @ terms(F, Q))               # background and five classes
    P = guided_filter(P, guide=color(I))       # edge-preserving smoothing
    P = P * (mean(P) + 0.02) ** -0.2           # relax rare classes
    return argmax(resize(P, image.shape))
\end{lstlisting}
\end{minipage}

In these algorithms, \texttt{terms} denotes the linear and saturated quadratic functions of the normalized features, and \texttt{w}, \texttt{W}, and \texttt{b} are the coefficients fitted on the training set.

\section{Search Details}
\label{app:search}
\noindent\textbf{LLM and Environment.} We adopt Claude Opus 5.6 as the LLM of \method{}. It works in a sandbox with a CPU, where it writes and executes code, reads the numerical results, and views the failure cases as images. The LLM can access the training and validation sets, while the test set is only used by the final evaluation script. After the search, the algorithms are fixed and the LLM is not used at inference.

\noindent\textbf{Instructions.} Human input is limited to the goal, the constraints, and general suggestions, while the features, formulas, edits, and code are produced by the LLM. The instructions given to the LLM before the search are summarized as follows, where the wording is condensed for clarity:
\begin{lstlisting}[language={}]
Goal:        write a segmentation algorithm with the highest Dice and the lowest CPU latency.
Data:        use the training and validation sets only, and never read the test set.
Tools:       classical image processing and explicit formulas, without neural networks.
Suggestion:  classical algorithms such as Otsu thresholding can be combined with formulas.
Length:      treat the formula length as a hyperparameter.
\end{lstlisting}

\noindent\textbf{Operator Library.} Table~\ref{tab:library} lists the operators adopted by the discovered algorithms. The first six families correspond to those analyzed in Section~\ref{sec:operators}, and the last family processes regions and boundaries.

\begin{table}[!htb]
  \centering\small
  \caption{\textbf{Classical operators adopted by the discovered algorithms.} The operators are grouped by the image cue that they describe, and each of them is computed at one or several scales.}
  \label{tab:library}
  \begin{tabularx}{\linewidth}{lX}
    \toprule
    Family & Operators \\
    \midrule
    Intensity and color & Gaussian smoothing, logarithmic intensity, optical density, color ratios, saturation, rank within the image \\
    Local contrast & Difference of Gaussians, local normalization, difference to neighboring positions in four directions \\
    Edge and texture & Sobel gradient, structure tensor, local standard deviation, Laplacian energy, gradient convergence \\
    Threshold & Otsu thresholding with two and three classes, soft thresholds, masks of dark, bright, and metallic pixels \\
    Morphology & Dilation, erosion, opening, closing, line-shaped opening, connected components \\
    Position & Image coordinates, distance to the border, distance to the center \\
    Region and boundary & Multi-level thresholding, polar dynamic programming, local Otsu, hole filling, guided filter \\
    \bottomrule
  \end{tabularx}
\end{table}

\noindent\textbf{Refinement Process.} The search starts from the algorithms written in the earlier rounds and refines them with LGR. Table~\ref{tab:edits} presents representative edits and the resulting decisions. We observe that the accepted edits mainly introduce new sources of information, such as group-specific formulas and matched filters on BUSI and products of features on m2caiSeg. In contrast, edits that only increase the complexity of an existing stage are usually rejected. The refinement stops when further edits no longer improve the Dice, which is calculated by cross-validation on the training set of each dataset.

\begin{table}[!htb]
  \centering\small
  \caption{\textbf{Representative edits during the search.} The change denotes the difference of Dice (\%) in cross-validation on the training set. For BUSI, the first three edits are evaluated on the evidence map, and all the others are evaluated on the final mask.}
  \label{tab:edits}
  \begin{tabularx}{\linewidth}{lXcc}
    \toprule
    Dataset & Edit & Change & Decision \\
    \midrule
    BUSI & Use separate formulas for small and large lesions & $+2.1$ & Accepted \\
    & Add separate formulas for dark and bright lesions & $+0.6$ & Accepted \\
    & Add matched filters at neighboring positions & $+1.9$ & Accepted \\
    & Add interaction terms to the region formula & No gain & Rejected \\
    & Apply an additional contour refinement to the final mask & No gain & Rejected \\
    & Refine the selected region with local Otsu thresholds & $+0.4$ & Accepted \\
    \midrule
    DSB 2018 & Add products of features for stained and grayscale images & Overfitting & Rejected \\
    & Fit stained and grayscale images with separate formulas & Improved & Accepted \\
    \midrule
    m2caiSeg & Add a second formula on the context of class maps & $+0.2$ & Rejected \\
    & Add pairwise products of key features & $+2.3$ & Accepted \\
    & Extend the products to 28 features and add a guided filter & $+0.9$ & Accepted \\
    & Reduce the products from 378 to 120 & $-0.4$ & Rejected \\
    \bottomrule
  \end{tabularx}
\end{table}

\noindent\textbf{Validation.} All coefficients are fitted on the training set, where near-duplicate images are kept in the same fold for BUSI and DSB 2018, and frames of the same surgical scene are kept in the same fold for m2caiSeg. In this way, the images for verifying an edit are always independent of the images for fitting the coefficients of the algorithm.

\section{Dataset and Baseline Details}
\label{app:datasets}
\noindent\textbf{Datasets.} Table~\ref{tab:datasets} summarizes the three datasets. BUSI was collected from 600 female patients at Baheya Hospital in Egypt. DSB 2018 refers to the stage-1 training set of the 2018 Data Science Bowl, where our training split contains 377 fluorescence, 81 stained, and 11 grayscale images. The images of m2caiSeg are sampled from laparoscopic videos of the m2cai16-tool dataset, and we follow its official split for training and testing.

\begin{table}[!htb]
  \centering\small
  \setlength{\tabcolsep}{8pt}
  \caption{\textbf{Overview of the datasets.} The splits denote the numbers of training, validation, and test images. For m2caiSeg, 39 of the 245 training images are held out to select the baseline models.}
  \label{tab:datasets}
  \resizebox{\linewidth}{!}{%
  \begin{tabular}{lllcc}
    \toprule
    Dataset & Modality & Target & Images & Split \\
    \midrule
    BUSI~\citep{al2020dataset} & Breast ultrasound & Lesion & 647 & 452/64/131 \\
    DSB 2018~\citep{caicedo2019nucleus} & Microscopy & Nuclei & 670 & 469/66/135 \\
    m2caiSeg~\citep{maqbool2020m2caiseg} & Laparoscopy & Instrument, liver, fat, gallbladder, upper wall & 307 & 245/--/62 \\
    \bottomrule
  \end{tabular}}
\end{table}

\noindent\textbf{Deep Networks.} We adopt the official implementations of UNeXt, TransUNet, U-KAN, U-Mamba, and U-RWKV, and only change the number of output classes. For nnU-Net, we use the architecture planned for $256\times256$ inputs with channels from 32 to 512. For U-Mamba, we use the variant with the Mamba block at the bottleneck. TransUNet uses the R50-ViT-B/16 architecture. Since the official operator of U-RWKV only supports GPUs, we implement an equivalent version with the same linear complexity to measure its latency on a single CPU thread.

\noindent\textbf{Few-Shot Methods.} FAMNet and C-Graph were originally trained on base classes and then applied to novel classes. In our setting, they are directly trained on the sampled images, so that all methods use the same annotations. Therefore, their results are not directly comparable with those reported in the original papers.

\noindent\textbf{Kartezio.} Each program contains 30 nodes, and each generation produces five offspring for 20,000 iterations with IoU as the fitness. We evolve one program for each class of m2caiSeg and merge their outputs. For the few-shot settings, one program is evolved for each seed and each class without selection.

\section{Additional Few-Shot Results}
\label{app:fewshot}
\noindent\textbf{Protocol.} We use five random seeds from 0 to 4. For each seed, the images of the 1-shot, 3-shot, and 5-shot settings are nested, and the first images of different seeds are distinct. For BUSI and DSB 2018, near-duplicate images are not sampled together. For m2caiSeg, the images of each seed come from different surgical scenes, and the first image contains all five classes. \method{} adopts one algorithm written by the LLM for all three datasets, which shares the same operators and hyperparameters and contains no prior of a specific dataset. These settings are determined only on CamVid~\citep{brostow2009semantic}, a public dataset of road scenes, and are shared by all seeds and settings. For each seed and setting, the coefficients are fitted only on the sampled images without LGR. With 3 and 5 images, the threshold and the bias of each class are determined by leave-one-out validation within the sampled images. The region stage also follows these annotations, where the region with the highest score is selected if each image contains a single target, all regions above the threshold are preserved if it contains multiple targets, and each pixel is assigned to the class with the highest evidence for multiple classes. The remaining training images, the validation set, and the test set are not used for fitting or selection.

\noindent\textbf{Results.} Table~\ref{tab:seeds} lists the Dice of each random seed for the few-shot results in Table~\ref{tab:fewshot}, and Table~\ref{tab:fewshot_class} reports the Dice of each class on m2caiSeg. Highlighting in both tables follows Table~\ref{tab:binary}.

\begin{table}[!ht]
  \centering\small
  \setlength{\tabcolsep}{3pt}
  \caption{\textbf{Few-shot Dice (\%) of each random seed.} S0 to S4 denote the five seeds. All methods use the same annotated images under each seed, and their mean and standard deviation are reported in Table~\ref{tab:fewshot}.}
  \label{tab:seeds}
  \resizebox{\linewidth}{!}{%
  \begin{tabular}{l*{15}{c}}
    \toprule
    \multirow{2}{*}{Method} & \multicolumn{5}{c}{1-shot} & \multicolumn{5}{c}{3-shot} & \multicolumn{5}{c}{5-shot} \\
    \cmidrule(lr){2-6}\cmidrule(lr){7-11}\cmidrule(lr){12-16}
    & S0 & S1 & S2 & S3 & S4 & S0 & S1 & S2 & S3 & S4 & S0 & S1 & S2 & S3 & S4 \\
    \midrule
    \multicolumn{16}{l}{\textit{BUSI}} \\
    \midrule
    U-Net~\citep{ronneberger2015u} & 2.40 & 0.08 & 0.74 & 20.26 & 0.74 & 6.61 & 5.45 & 23.07 & 25.81 & 31.40 & 22.09 & 15.63 & 22.57 & 32.08 & 31.88 \\
    UNeXt~\citep{valanarasu2022unext} & 2.77 & 0.77 & 2.53 & 20.97 & 4.40 & 10.02 & 17.65 & 15.67 & 27.00 & 30.97 & 26.98 & 18.71 & 19.18 & 29.91 & 27.47 \\
    nnU-Net~\citep{isensee2021nnu} & \underline{13.95} & \textbf{12.19} & \underline{8.61} & 30.62 & 24.63 & 18.94 & \underline{22.07} & 22.08 & 27.35 & 32.81 & 24.68 & 25.73 & 20.49 & 30.17 & 32.70 \\
    TransUNet~\citep{chen2024transunet} & 1.31 & 1.30 & 3.38 & 22.93 & \underline{25.34} & 19.95 & 17.18 & 22.92 & 19.62 & 38.44 & 33.15 & 12.73 & 22.36 & 31.61 & 40.38 \\
    U-KAN~\citep{li2025ukan} & 6.86 & 6.29 & 6.16 & 16.11 & 4.64 & 10.88 & 16.03 & 12.24 & 20.57 & 23.58 & 16.40 & 18.75 & 16.94 & 25.81 & 18.86 \\
    U-Mamba~\citep{ma2024umamba} & 0.18 & 0.05 & 0.30 & 1.85 & 1.21 & 0.42 & 3.54 & 3.22 & 0.24 & 15.93 & 3.62 & 10.03 & 9.81 & 14.98 & 14.93 \\
    U-RWKV~\citep{ye2025urwkv} & 6.53 & 2.87 & 3.82 & 13.79 & 5.35 & 5.53 & 2.97 & 13.63 & 5.68 & 14.37 & 22.36 & 4.71 & 11.07 & 19.47 & 14.02 \\
    \midrule
    FAMNet~\citep{bo2025famnet} & 10.66 & 0.06 & 2.98 & \underline{32.67} & 16.48 & \underline{39.86} & 16.64 & \underline{26.51} & \textbf{47.81} & \underline{45.36} & \underline{47.97} & \underline{42.87} & \textbf{45.44} & \textbf{52.20} & \underline{50.25} \\
    C-Graph~\citep{bo2026contrastive} & 4.98 & 6.71 & \textbf{12.81} & 17.61 & 15.07 & 33.67 & 20.18 & 25.64 & 25.48 & 33.97 & 35.59 & 35.54 & 26.70 & 41.20 & 37.90 \\
    \midrule
    Kartezio~\citep{cortacero2023evolutionary} & 2.09 & 0.43 & 2.40 & 2.65 & 20.90 & 14.67 & 13.92 & 22.76 & 19.71 & 17.80 & 17.74 & 23.01 & 16.88 & 28.60 & 25.35 \\
    \midrule
    \rowcolor{highlight}\method{} (Ours) & \textbf{21.09} & \underline{7.19} & 3.31 & \textbf{52.76} & \textbf{44.90} & \textbf{49.93} & \textbf{44.26} & \textbf{31.21} & \underline{39.60} & \textbf{49.60} & \textbf{49.33} & \textbf{48.04} & \underline{39.64} & \underline{50.29} & \textbf{56.98} \\
    \midrule
    \multicolumn{16}{l}{\textit{DSB 2018}} \\
    \midrule
    U-Net~\citep{ronneberger2015u} & \underline{64.35} & 61.43 & \underline{64.19} & \textbf{67.89} & 60.09 & 66.72 & 46.95 & \underline{70.65} & \underline{72.20} & \underline{67.99} & 69.33 & 70.65 & 70.78 & 70.50 & 67.84 \\
    UNeXt~\citep{valanarasu2022unext} & 61.46 & 51.16 & 60.64 & 62.22 & 53.96 & 60.67 & 40.44 & 62.04 & 63.79 & 61.13 & 63.62 & 65.38 & 67.08 & 72.36 & 61.15 \\
    nnU-Net~\citep{isensee2021nnu} & 61.10 & \underline{63.46} & 63.15 & 62.63 & 52.72 & 67.51 & \underline{64.09} & 66.18 & 67.29 & 57.89 & 68.07 & 62.53 & 68.26 & 69.89 & 52.00 \\
    TransUNet~\citep{chen2024transunet} & 61.76 & 45.74 & 58.80 & 50.21 & 65.82 & 62.20 & 30.86 & 65.60 & 61.43 & 66.78 & 68.25 & 67.40 & 71.13 & 65.31 & 63.95 \\
    U-KAN~\citep{li2025ukan} & 63.55 & 50.20 & 53.52 & 58.88 & 53.65 & 56.97 & 35.48 & 59.16 & 62.08 & 48.60 & 63.13 & 51.87 & 56.08 & 64.88 & 50.06 \\
    U-Mamba~\citep{ma2024umamba} & 40.85 & 43.23 & 44.28 & 42.29 & 51.19 & 64.23 & 53.64 & 62.73 & 50.84 & 57.58 & 68.50 & 63.32 & 67.25 & 56.71 & 56.74 \\
    U-RWKV~\citep{ye2025urwkv} & 64.04 & 57.90 & 58.37 & 63.22 & 45.18 & 65.00 & 28.56 & 66.69 & 70.38 & 60.95 & 67.01 & 63.89 & 68.30 & 69.13 & 66.39 \\
    \midrule
    FAMNet~\citep{bo2025famnet} & 56.55 & 58.63 & 56.34 & 56.64 & 44.56 & 62.67 & \textbf{67.95} & 58.82 & 66.58 & 54.58 & 63.08 & 66.64 & 61.29 & 64.80 & 52.79 \\
    C-Graph~\citep{bo2026contrastive} & 45.55 & 38.44 & 47.14 & 41.12 & 36.66 & 60.18 & 52.78 & 54.91 & 51.54 & 58.61 & 65.77 & 58.58 & 64.39 & 57.65 & 60.11 \\
    \midrule
    Kartezio~\citep{cortacero2023evolutionary} & \textbf{69.54} & 39.91 & 59.94 & \underline{64.23} & \underline{66.30} & \underline{73.58} & 56.27 & \textbf{76.92} & 71.68 & \textbf{72.31} & \underline{71.75} & \underline{77.64} & \textbf{75.43} & \textbf{82.63} & \underline{67.88} \\
    \midrule
    \rowcolor{highlight}\method{} (Ours) & 59.17 & \textbf{69.48} & \textbf{65.35} & 62.77 & \textbf{70.34} & \textbf{76.06} & 58.06 & 70.30 & \textbf{78.86} & 63.70 & \textbf{77.40} & \textbf{79.65} & \underline{74.76} & \underline{78.43} & \textbf{70.92} \\
    \midrule
    \multicolumn{16}{l}{\textit{m2caiSeg}} \\
    \midrule
    U-Net~\citep{ronneberger2015u} & 19.44 & 30.19 & 22.56 & 31.57 & \underline{39.77} & 43.95 & 45.89 & 29.50 & 28.38 & 28.19 & 44.98 & 45.99 & 42.09 & 43.22 & 46.73 \\
    UNeXt~\citep{valanarasu2022unext} & 12.80 & 23.58 & 21.76 & 22.87 & 34.23 & 38.11 & 39.11 & 25.48 & 23.16 & 27.68 & 39.94 & 38.82 & 36.24 & 30.90 & 38.39 \\
    nnU-Net~\citep{isensee2021nnu} & 19.69 & \underline{32.73} & 24.47 & \underline{32.31} & 34.97 & 45.51 & 44.17 & 30.01 & \underline{31.71} & 28.90 & 45.58 & 45.75 & 37.83 & 44.56 & 42.27 \\
    TransUNet~\citep{chen2024transunet} & \underline{22.59} & 29.28 & 23.62 & 26.29 & 32.48 & 44.33 & 41.81 & 27.98 & 24.82 & 28.43 & 46.49 & 48.47 & 38.63 & 38.52 & 43.80 \\
    U-KAN~\citep{li2025ukan} & 11.23 & 23.44 & 20.87 & 19.44 & 32.65 & 36.77 & 35.75 & 21.08 & 17.72 & 23.14 & 38.55 & 38.39 & 31.52 & 26.36 & 32.94 \\
    U-Mamba~\citep{ma2024umamba} & 12.01 & 20.85 & 14.62 & 12.59 & 23.31 & 33.52 & 32.27 & 19.67 & 16.41 & 21.83 & 35.59 & 34.11 & 31.25 & 25.70 & 35.29 \\
    U-RWKV~\citep{ye2025urwkv} & 13.36 & 23.32 & 18.15 & 10.77 & 26.65 & 38.33 & 36.02 & 22.61 & 17.09 & 21.32 & 41.24 & 39.94 & 36.95 & 29.70 & 35.40 \\
    \midrule
    FAMNet~\citep{bo2025famnet} & 10.64 & 29.40 & \underline{24.77} & 21.03 & 35.68 & \underline{47.89} & \textbf{53.73} & \textbf{33.67} & 30.11 & \underline{34.06} & \underline{54.58} & \textbf{56.98} & \textbf{46.13} & \underline{47.33} & \textbf{54.01} \\
    C-Graph~\citep{bo2026contrastive} & 11.46 & 25.82 & 23.07 & 17.19 & 27.41 & 36.26 & 40.77 & 24.47 & 17.88 & 27.21 & 42.92 & 43.49 & 37.01 & 29.17 & 42.32 \\
    \midrule
    Kartezio~\citep{cortacero2023evolutionary} & 14.03 & 19.47 & 12.00 & 15.66 & 21.35 & 36.71 & 33.45 & 16.63 & 24.61 & 27.21 & 43.29 & 35.06 & 27.38 & 36.30 & 35.95 \\
    \midrule
    \rowcolor{highlight}\method{} (Ours) & \textbf{23.04} & \textbf{37.17} & \textbf{28.37} & \textbf{35.15} & \textbf{41.58} & \textbf{51.32} & \underline{50.06} & \underline{30.60} & \textbf{35.09} & \textbf{35.80} & \textbf{55.16} & \underline{53.14} & \underline{44.39} & \textbf{53.32} & \underline{53.54} \\
    \bottomrule
  \end{tabular}}
\end{table}

\begin{table}[!ht]
  \centering\small
  \caption{\textbf{Few-shot Dice (\%) of each class on m2caiSeg.} Results are averaged over five random seeds.}
  \label{tab:fewshot_class}
  \resizebox{\linewidth}{!}{%
  \begin{tabular}{lccccc}
    \toprule
    Method & Instrument & Liver & Fat & Gallbladder & Upper wall \\
    \midrule
    \multicolumn{6}{l}{\textit{1-shot}} \\
    \midrule
    U-Net~\citep{ronneberger2015u} & \textbf{33.82}$\pm$14.58 & 31.19$\pm$12.79 & 36.88$\pm$13.15 & \textbf{27.46}$\pm$16.16 & 14.16$\pm$5.78 \\
    UNeXt~\citep{valanarasu2022unext} & 24.98$\pm$18.70 & 21.89$\pm$15.80 & 36.01$\pm$9.91 & 20.93$\pm$11.71 & 11.42$\pm$5.12 \\
    nnU-Net~\citep{isensee2021nnu} & \underline{28.40}$\pm$13.60 & 36.93$\pm$8.43 & 37.75$\pm$15.01 & \underline{23.52}$\pm$14.13 & 17.57$\pm$5.00 \\
    TransUNet~\citep{chen2024transunet} & 14.19$\pm$10.50 & \underline{42.17}$\pm$15.13 & \textbf{51.20}$\pm$6.16 & 10.19$\pm$7.01 & 16.50$\pm$8.51 \\
    U-KAN~\citep{li2025ukan} & 19.77$\pm$12.97 & 29.02$\pm$11.76 & 24.34$\pm$12.25 & 21.23$\pm$13.16 & 13.27$\pm$6.25 \\
    U-Mamba~\citep{ma2024umamba} & 8.38$\pm$6.12 & 28.82$\pm$13.53 & 17.50$\pm$14.35 & 13.71$\pm$9.64 & 14.96$\pm$5.21 \\
    U-RWKV~\citep{ye2025urwkv} & 14.59$\pm$13.34 & 24.09$\pm$15.37 & 22.17$\pm$11.20 & 16.48$\pm$12.36 & 14.92$\pm$7.05 \\
    \midrule
    FAMNet~\citep{bo2025famnet} & 25.06$\pm$14.41 & 34.69$\pm$16.29 & 27.20$\pm$10.41 & 13.15$\pm$10.54 & 21.43$\pm$6.64 \\
    C-Graph~\citep{bo2026contrastive} & 11.27$\pm$10.38 & 30.37$\pm$14.50 & 24.53$\pm$5.31 & 15.78$\pm$11.55 & \textbf{22.98}$\pm$5.58 \\
    \midrule
    Kartezio~\citep{cortacero2023evolutionary} & 15.88$\pm$17.52 & 14.62$\pm$5.50 & 31.18$\pm$9.77 & 5.58$\pm$5.12 & 15.25$\pm$7.47 \\
    \midrule
    \rowcolor{highlight}\method{} (Ours) & 27.17$\pm$19.52 & \textbf{43.52}$\pm$6.22 & \underline{50.66}$\pm$8.61 & 22.28$\pm$13.47 & \underline{21.68}$\pm$4.98 \\
    \midrule
    \multicolumn{6}{l}{\textit{3-shot}} \\
    \midrule
    U-Net~\citep{ronneberger2015u} & 40.41$\pm$15.08 & 43.93$\pm$20.33 & 42.43$\pm$6.19 & \textbf{33.13}$\pm$20.96 & 16.01$\pm$8.42 \\
    UNeXt~\citep{valanarasu2022unext} & 32.38$\pm$14.94 & 41.99$\pm$19.34 & 37.80$\pm$8.42 & 29.11$\pm$17.00 & 12.26$\pm$5.71 \\
    nnU-Net~\citep{isensee2021nnu} & 37.15$\pm$13.69 & 49.21$\pm$17.18 & 46.53$\pm$7.72 & 31.97$\pm$17.52 & 15.45$\pm$7.67 \\
    TransUNet~\citep{chen2024transunet} & 28.55$\pm$22.51 & 48.30$\pm$17.77 & \underline{51.30}$\pm$5.05 & 20.07$\pm$15.39 & 19.15$\pm$7.48 \\
    U-KAN~\citep{li2025ukan} & 25.28$\pm$18.19 & 39.52$\pm$17.76 & 31.05$\pm$9.83 & 24.20$\pm$17.73 & 14.42$\pm$9.11 \\
    U-Mamba~\citep{ma2024umamba} & 15.38$\pm$7.17 & 41.86$\pm$18.15 & 27.57$\pm$11.53 & 24.76$\pm$17.31 & 14.14$\pm$7.97 \\
    U-RWKV~\citep{ye2025urwkv} & 19.39$\pm$17.64 & 44.12$\pm$18.39 & 33.62$\pm$4.75 & 22.65$\pm$25.76 & 15.59$\pm$11.55 \\
    \midrule
    FAMNet~\citep{bo2025famnet} & \textbf{44.23}$\pm$14.33 & \textbf{54.87}$\pm$14.95 & 47.05$\pm$9.49 & \underline{32.39}$\pm$22.60 & \textbf{20.91}$\pm$10.56 \\
    C-Graph~\citep{bo2026contrastive} & 20.92$\pm$14.46 & 44.29$\pm$12.79 & 34.51$\pm$7.87 & 26.17$\pm$21.55 & \underline{20.70}$\pm$9.44 \\
    \midrule
    Kartezio~\citep{cortacero2023evolutionary} & 33.24$\pm$11.04 & 44.12$\pm$20.58 & 30.39$\pm$11.19 & 18.79$\pm$17.66 & 12.08$\pm$8.87 \\
    \midrule
    \rowcolor{highlight}\method{} (Ours) & \underline{43.94}$\pm$11.75 & \underline{53.85}$\pm$18.99 & \textbf{57.02}$\pm$7.80 & 28.18$\pm$25.10 & 19.89$\pm$12.40 \\
    \midrule
    \multicolumn{6}{l}{\textit{5-shot}} \\
    \midrule
    U-Net~\citep{ronneberger2015u} & 50.64$\pm$6.61 & 65.03$\pm$4.56 & 45.06$\pm$6.11 & 48.01$\pm$4.96 & 14.27$\pm$6.50 \\
    UNeXt~\citep{valanarasu2022unext} & 40.36$\pm$9.87 & 56.06$\pm$4.88 & 35.55$\pm$8.21 & 39.84$\pm$5.50 & 12.48$\pm$3.28 \\
    nnU-Net~\citep{isensee2021nnu} & 50.36$\pm$5.29 & 65.27$\pm$3.04 & 41.24$\pm$17.32 & 50.11$\pm$5.23 & 9.01$\pm$3.96 \\
    TransUNet~\citep{chen2024transunet} & 47.25$\pm$15.55 & 65.20$\pm$4.70 & 49.76$\pm$7.82 & 38.71$\pm$12.36 & 15.00$\pm$8.34 \\
    U-KAN~\citep{li2025ukan} & 29.75$\pm$14.65 & 54.81$\pm$5.79 & 35.04$\pm$6.99 & 36.13$\pm$10.74 & 12.02$\pm$5.65 \\
    U-Mamba~\citep{ma2024umamba} & 26.22$\pm$4.07 & 55.91$\pm$5.98 & 30.25$\pm$13.63 & 38.14$\pm$8.48 & 11.40$\pm$5.34 \\
    U-RWKV~\citep{ye2025urwkv} & 31.47$\pm$16.42 & 62.64$\pm$5.69 & 34.74$\pm$5.48 & 43.12$\pm$7.49 & 11.25$\pm$7.10 \\
    \midrule
    FAMNet~\citep{bo2025famnet} & \textbf{59.80}$\pm$7.46 & \underline{69.34}$\pm$5.74 & \underline{53.05}$\pm$11.14 & \underline{55.14}$\pm$6.49 & \textbf{21.71}$\pm$5.83 \\
    C-Graph~\citep{bo2026contrastive} & 40.53$\pm$12.67 & 57.91$\pm$7.48 & 38.83$\pm$10.47 & 41.49$\pm$11.30 & 16.15$\pm$9.03 \\
    \midrule
    Kartezio~\citep{cortacero2023evolutionary} & 41.91$\pm$13.01 & 56.23$\pm$12.93 & 30.28$\pm$13.67 & 40.26$\pm$8.35 & 9.29$\pm$9.00 \\
    \midrule
    \rowcolor{highlight}\method{} (Ours) & \underline{56.75}$\pm$6.20 & \textbf{71.87}$\pm$3.80 & \textbf{56.26}$\pm$15.63 & \textbf{57.56}$\pm$3.46 & \underline{17.09}$\pm$5.72 \\
    \bottomrule
  \end{tabular}}
\end{table}

\clearpage
\section{Additional Qualitative Results}
\label{app:visual}
\begin{figure}[!htb]
  \centering
  \includegraphics[width=\linewidth]{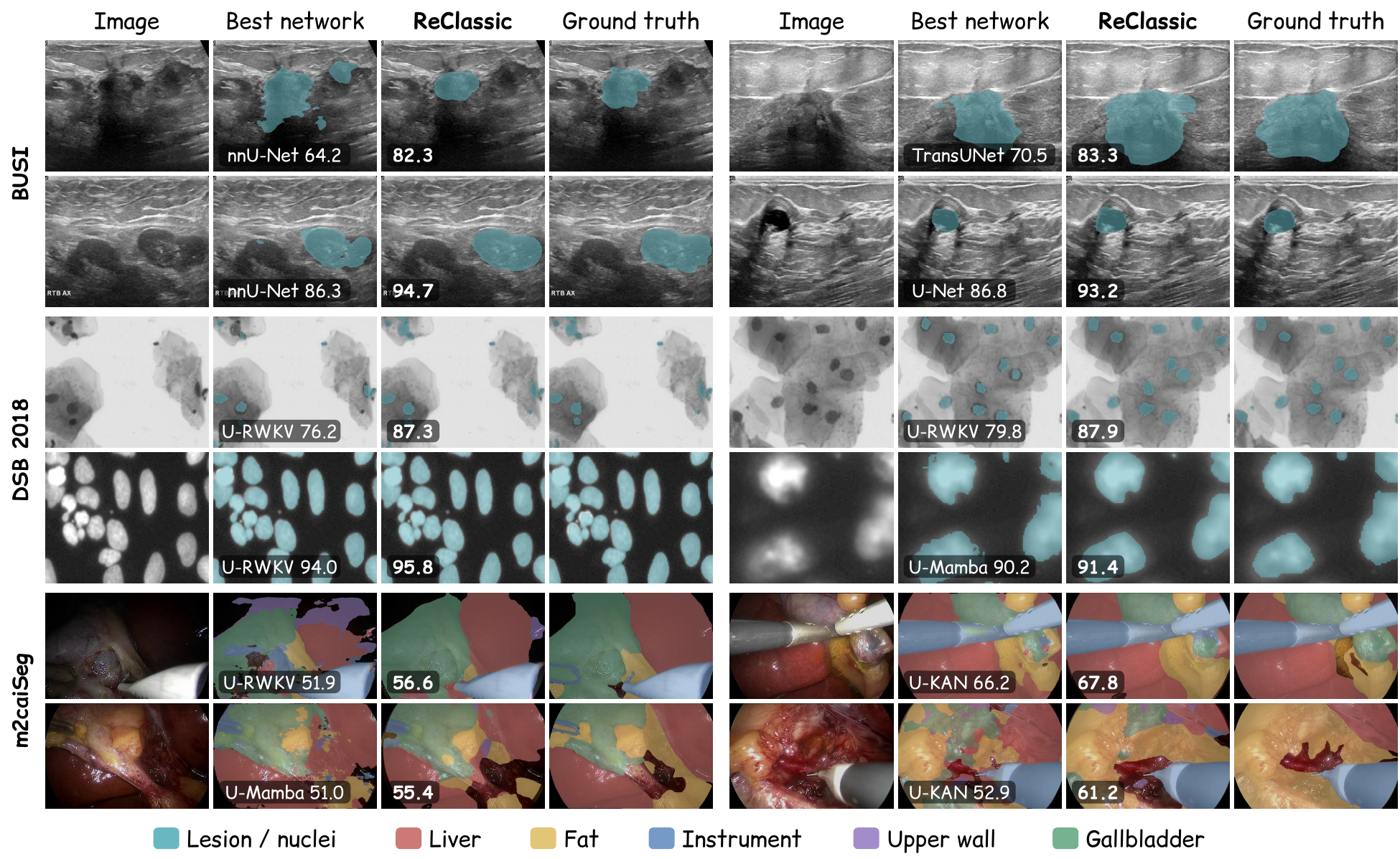}
  \caption{\textbf{More qualitative comparisons of \method{} and deep networks.} The selection of cases and networks, the calculation of Dice (\%), and the cropping of DSB 2018 images follow Fig.~\ref{fig:qualitative}.}
  \label{fig:qualitative_app}
\end{figure}

Fig.~\ref{fig:qualitative_app} presents more visual comparisons under the same setting as Fig.~\ref{fig:qualitative}. For breast ultrasound, \method{} avoids the fragmented regions and the responses on neighboring structures. For nuclei, the differences are mainly located at the boundaries. For laparoscopic images, the regions of \method{} are more continuous, while both methods remain far from the annotation in the last two cases, where bleeding and dissected tissues make the boundaries between classes difficult to identify.

\end{document}